\documentclass[10pt,twocolumn,letterpaper]{article}

\usepackage[pagenumbers]{cvpr}

\usepackage{bm}
\usepackage{tabularx}
\usepackage{siunitx}
\usepackage{sansmath}
\usepackage{pgfplots}
\usetikzlibrary{arrows.meta}
\usetikzlibrary{backgrounds,calc}
\pgfplotsset{compat=1.18}

\usepackage{changepage}

\newcommand{\ours}{\textsc{ClearCut}\xspace}
\newcommand{\oursOne}{\textsc{Clear}\xspace}
\newcommand{\oursTwo}{\textsc{Cut}\xspace}

\newcommand{\R}{\mathbb{R}}

\definecolor{cvprblue}{rgb}{0.21,0.49,0.74}
\usepackage[pagebackref,breaklinks,colorlinks,allcolors=cvprblue]{hyperref}

\def\confName{CVPR}
\def\confYear{2027}

\title{Reconstruct What Matters: Representation Cleaning for Sparse Autoencoders}

\author{Robin Hesse$^*$\ \ \ \ \ \ \ \ \ Amin Parchami-Araghi$^*$\ \ \ \ \ \ \ \ \ Umut Kaan Kavaklı\ \ \ \ \ \ \ \ \ Bernt Schiele\\
Max Planck Institute for Informatics, Saarland Informatics Campus\\
{\normalsize $^*$equal contribution\vspace{-1em}}
}

\begin{document}
\maketitle
\begin{abstract}
Mechanistic interpretability aims to uncover how deep neural networks (DNNs) represent and process information, for example, by mapping neural representations to semantically meaningful concepts. In this context, sparse autoencoders (SAEs) have emerged as popular tools for learning more monosemantic features by reconstructing neural activations as sparse combinations of features. While the resulting features can be more interpretable, the reconstruction objective does not consider how the downstream model uses the activations to produce its output. The SAE can therefore learn interpretable features that have little relevance for the model's output, limiting their utility for several mechanistic interpretability applications such as identifying concepts that drive decisions or steering model behavior. In this work, we address this mismatch at two levels: \textit{(i)} the representational level and \textit{(ii)} the semantic level of the SAE dictionary. Specifically, we first propose \oursOne, a representation cleaning approach that removes components with little influence on downstream computation from the reconstruction target. This allows the SAE to devote its limited capacity to components with greater downstream influence, improving the sparsity--output-reconstruction trade-off. Second, we propose \oursTwo, a semantic reweighting approach that uses each sample's retained magnitude after \oursOne cleaning as a relevance signal, indicating the task relevance of that sample. By emphasizing the reconstruction of samples with greater retained magnitude, we encourage the SAE to learn more task-relevant concepts. Our experiments demonstrate that the combined \ours improves existing SAEs in both downstream fidelity and the task relevance of the learned concepts.
\end{abstract}

\section{Introduction}

\begin{figure}
    \centering

    \input{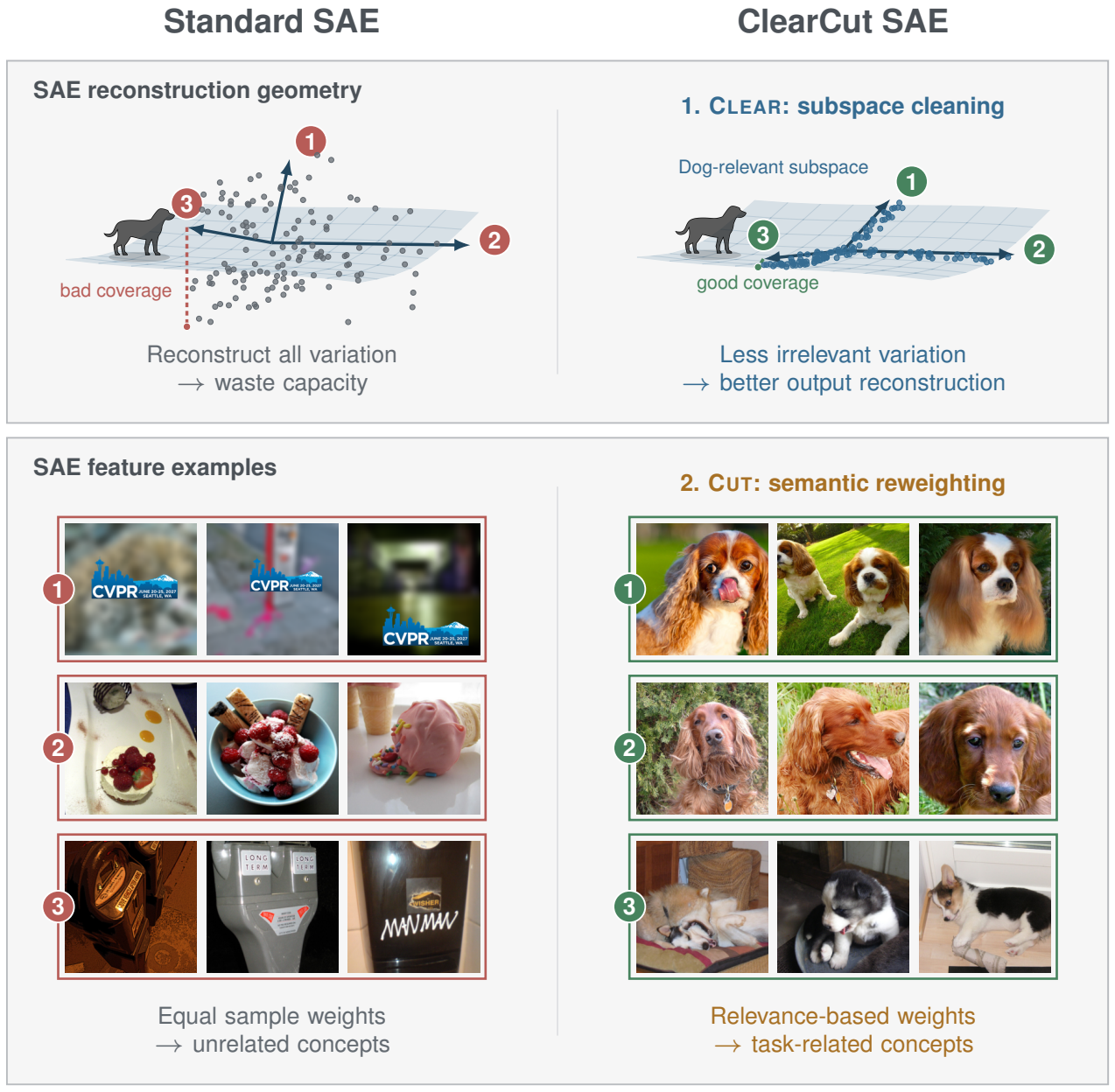}
    \vspace{-1.5em}
    \caption{\textbf{Reconstructing what matters.} To provide an illustrative example of our \ours objective, we consider a dog breed classifier classifying 50 dog classes of ImageNet, whose representation is being studied using SAEs trained on a diverse probing dataset, including both (relevant) dog images and (irrelevant) non-dog images. \textbf{Top:} Standard SAEs reconstruct all representational variation, including components with little downstream influence. Our method \oursOne removes these components, simplifying the reconstruction. \textbf{Bottom:} Equal sample weights for the SAE reconstruction can yield coherent features for unrelated content, such as logos and ice creams. Our method \oursTwo weights samples by their downstream relevance, encouraging more task-relevant features, such as different dog breeds.}
        \label{fig:teaser}
\end{figure}

Deep neural networks (DNNs) are deployed across many aspects of everyday life, making it essential to understand how they operate; \eg, to diagnose erroneous predictions~\cite{lapuschkin2019unmasking}, ensure alignment with societal values~\citep{Fang:2026:ALV, Sharkey:2025:OPM}, or to discover new knowledge about the task at hand~\cite{schut2023bridging,Simon:2025:InterPLM}. To address this need, \textit{mechanistic interpretability} aims to ``open up'' DNNs by explaining their representations or underlying computations. In this context, \textit{sparse autoencoders} (SAEs)~\cite{Bussmann:2024:BSA,Bricken:2023:Monosemanticity,Rajamanoharan:2024:JAI} have emerged as key tools for improving the interpretability of neural representations. They learn a mapping to a sparse space where each feature ideally corresponds to a single interpretable concept.

However, SAEs are trained to identify interpretable concepts by reconstructing activation vectors across the probing dataset. This does not ensure that the learned concepts are relevant for the downstream task. For example, applying SAEs to a dog classification model with the full ImageNet dataset~\cite{Deng:2009:Imagenet,Russakovsky:2015:ILS} as probe can yield many non-dog concepts, even when they contribute little to the task (\cf \cref{fig:teaser}, bottom-left). In fact, one can find interpretable concepts even when applying SAEs to \textit{randomly initialized} DNNs~\citep{Heap:2026:AIM}, showing that SAE training is detached from the downstream computation. In contrast, various interpretability applications, such as identifying the concepts that drive decisions, steering model outputs~\cite{Cywinski:2025:SAEuron}, or gaining task knowledge~\cite{schut2023bridging,Simon:2025:InterPLM}, require concepts that are \emph{relevant to the downstream tasks}.
In this work, we aim to address this mismatch by accounting for downstream relevance in both \textit{(i)} which part of the representation SAEs reconstruct and \textit{(ii)} to which data points they devote their capacity.

\textit{(i)} SAEs face a central trade-off between sparsity and reconstruction fidelity~\citep{Rajamanoharan:2024:JAI}: stronger sparsity can improve interpretability but harms
reconstruction and downstream performance. However, part of the representation's complexity may come from components that have little effect on downstream computation~\citep{Zongur:2025:ASO}, and therefore reconstructing them wastes limited dictionary capacity without explaining the downstream model's behavior.
We thus propose \oursOne to clean neural representations as a pre-processing step for SAEs, removing functionally irrelevant components while approximately preserving model behavior (\cf \cref{fig:teaser}, \oursOne). By restricting reconstruction to the retained subspace, this step simplifies the modeling problem and directs dictionary capacity toward information used by downstream computation, improving downstream fidelity at equal sparsity in regimes where capacity is limited.

\textit{(ii)}
Although the above representation cleaning removes task-irrelevant components, data points with little task-relevant information can still have a nonzero projection onto the retained subspace. To put less emphasis on these data points, we propose \oursTwo, where we use the magnitude retained from the \oursOne step as a sample-level relevance signal and weight each sample's contribution to the reconstruction objective accordingly. By placing more emphasis on samples with greater retained magnitude, this semantic reweighting encourages the dictionary to devote more capacity to task-relevant content (\cf \cref{fig:teaser}, \oursTwo).

To summarize, \ours boosts existing SAEs
to focus on reconstructing what matters most for the task, rather than treating all representation components and samples equally.
Specifically, \textit{(i)} \oursOne's representation cleaning determines which components to reconstruct to improve the sparsity--downstream-fidelity trade-off, while \textit{(ii)} \oursTwo's semantic reweighting determines each sample's importance, pushing SAEs toward learning more task-related concepts. Our experiments empirically confirm improved downstream fidelity and task-relevance of the learned concepts.

\section{Related work}

\textit{Mechanistic interpretability} aims to understand how DNNs form decisions~\citep{Sharkey:2025:OPM}, \eg, by aligning neurons with human-interpretable concepts. A key challenge in this context is \textit{polysemanticity}, often attributed to superposition and the lack of a privileged basis~\citep{Elhage:2022:TMS}.
Dictionary learning methods~\cite{Fel:2023:HAU} aim to address this issue by decomposing representations into more monosemantic features via low-rank factorization~\citep{Graziani:2023:ConceptSVD,Zhang:2021:ICE,Fel:2023:Craft,Collins:2018:Dff}, clustering~\citep{Ghorbani:2019:ACE, Bagci:2026:DPN,Dreyer:2024:PTP,Hesse:2025:DPC}, or sparse coding~\citep{Rajamanoharan:2024:JAI,Bricken:2023:Monosemanticity,Bhalla:2024:Splice,Fel:2025:ASA}. The core objective across these methods is to reconstruct the original activations of the neural network. In contrast, our approach restricts reconstruction to a functionally relevant subspace and gives greater weight to samples that retain a larger fraction of their activation magnitude in that subspace. This directs limited capacity toward downstream-relevant information, improving the sparsity--output-reconstruction trade-off and encouraging the discovery of more task-relevant concepts.

\textit{Sparse autoencoders} (SAEs) are an instance of sparse dictionary learning (SDL) methods that have recently gained significant traction for interpreting intermediate and output representations of language models~\citep{Huben:2024:SAF,Templeton:2024:ClaudeSAE,Lieberum:2024:GemmaScope,Yun:2021:TransformerViz,Bussmann:2025:LML}, vision models~\citep{Rao:2024:Discover,Zaigrajew:2025:CLIPSAE,Lim:2024:PatchSAE,Parchami:2025:FaCT,Fel:2023:Craft}, and even text-to-image diffusion models~\citep{Cywinski:2025:SAEuron,Surkov:2026:OneStep}. The pursuit of a good sparsity--reconstruction trade-off
has led to the original L1-regularized SAEs~\citep{Huben:2024:SAF} to be extended to other variants that enforce a desired sparsity level while maintaining competitive reconstruction quality~\citep{Makhzani:2014:KSA,Gao:2024:Scaling,Bussmann:2024:BSA,Rajamanoharan:2024:JAI,Costa:2025:FFH}.
Since all the above SAE approaches utilize a reconstruction objective at the layer of interest, our method is complementary and can be used to guide them toward more task-relevant concepts.

\textit{End-to-end sparse autoencoders}~\citep{Braun:2024:IFI} (E2E SAEs) are the closest alternative to our proposed \oursOne. They optimize SAE parameters using downstream output reconstruction, with additional losses on intermediate layers to discourage reliance on alternative computational pathways. This shares \oursOne's goal of prioritizing functionally relevant information. However, without a reconstruction objective at the layer of interest, E2E SAEs can learn features that are not faithful to the representation under inspection, as acknowledged by \citet{Braun:2024:IFI} and confirmed in our experiments. \oursOne instead retains a reconstruction objective within the functionally relevant subspace of that representation.

\textit{Task relevance.} Identifying task-relevant concepts or features is a longstanding goal in explainable artificial intelligence. \textit{Attribution methods}~\cite{Bach:2015:PWE,Sundararajan:2017:AAD,Simonyan:2014:DIC,Petsiuk:2018:RIS} assign importance scores to intermediate neurons or input features to explain model decisions. \textit{Counterfactual explanations}~\cite{Goyal:2019:CVE,Wang:2023:CSM,Guidotti:2024:CEH,Verma:2024:CEA} identify changes or discriminative evidence that distinguish competing outputs. These methods may also reveal the task-relevant distinctions considered in our experiments. Our contribution is therefore not to uncover distinctions inaccessible to existing explanation methods, but to incorporate task relevance into unsupervised concept discovery with SAEs. Without concept annotations, we learn task-relevant concepts as explicit dictionary features whose activations can be inspected across inputs or manipulated for model steering.

\textit{Representation cleaning} -- a core component of our method -- has been explored in related forms across several domains. Pruning removes functionally irrelevant parameters for efficiency~\citep{Han:2015:LBW,Han:2016:DCC,Frankle:2019:LTH}, while dimensionality reduction methods (\eg, PCA, ICA, NMF) find compact representations without considering downstream computation~\citep{Hyvarinen:2000:ICA,Lee:19999:LPO}. \citet{Zongur:2025:ASO} decompose representations into relevant and irrelevant components for out-of-distribution detection, but consider only a single downstream layer. We extend this perspective to downstream computation across multiple layers and use the resulting functionally relevant subspaces to improve SAEs.

\section{Task-relevant sparse autoencoders}\label{sec:method}

Let $\mathcal{X} = \left\{ \mathbf{x}^{(i)}\, |\, i \in [1, \dots, N] \right\}$ be a dataset consisting of $N$ samples $\mathbf{x}^{(i)}$.
Further, let $f(\cdot)$ denote a feed-forward DNN that projects each sample to some representation $\mathbf{y}^{(i)} = f\! \left( \mathbf{x}^{(i)} \right)$.
We denote by $f^{(b \leftarrow a)}$ the mapping from layer $a$ to layer $b$, and split the network as
$f = f^{(L \leftarrow \ell+1)} \circ f^{(\ell \leftarrow 1)}$ for any intermediate layer $\ell \in [1, \dots, L]$.\footnote{For notational simplicity, this sequential formulation omits architectural details such as skip connections and parallel computations;
however, our proposed method can be readily extended to such architectures.
}

In sparse autoencoders (SAEs) for mechanistic interpretability, the goal is to decompose an intermediate representation $\mathbf{h}^{(\ell)} = f^{(\ell \leftarrow 1)}(\mathbf{x})$ at layer $\ell$ into a sparse representation $\mathbf{z}^{(\ell)}$, where each dimension (\ie, code) ideally corresponds to a distinct semantic concept (\eg, images of dogs). Here, $\mathbf{h}^{(\ell)} \in \mathbb{R}^d$ is assumed to be a vector, \eg, an individual feature map patch in a CNN or a token in a ViT.
An encoder $\mathrm{enc}(\cdot)$ maps $\mathbf{h}^{(\ell)}$ to a sparse latent representation $\mathbf{z}^{(\ell)} = \mathrm{enc}\!\left(\mathbf{h}^{(\ell)}\right)$, and a decoder $\mathrm{dec}(\cdot)$ reconstructs the original activation as $\hat{\mathbf{h}}^{(\ell)} = \mathrm{dec}\!\left(\mathbf{z}^{(\ell)}\right)$.
The SAE is optimized to minimize a reconstruction loss, typically the mean squared error,
$\mathcal{L}_{\mathrm{rec}} = \| \mathbf{h}^{(\ell)} - \hat{\mathbf{h}}^{(\ell)} \|_2^2$,
while encouraging sparsity in $\mathbf{z}^{(\ell)}$.
A common approach to encourage sparsity is to add an L1 regularization term on the latent codes,
$\mathcal{L}_{\mathrm{sparse}}
= \lambda \, \|\mathbf{z}^{(\ell)}\|_1$,
where $\lambda$ controls the sparsity–reconstruction trade-off. Alternatively, the latents can be enforced explicitly to be $k$-sparse~\citep{Makhzani:2014:KSA,Gao:2024:Scaling}, via a top-$k$ operator that retains only the $k$ largest components of $\mathbf{z}^{(\ell)}$ and sets the rest to zero, yielding a fixed sparsity level. In both cases, the objective is to achieve accurate reconstruction while maintaining a sparse and therefore more interpretable latent representation.

A common limitation of SAEs is that they aim to reconstruct intermediate activations across a probing dataset without accounting for the model's downstream task. We propose \ours to address this limitation by focusing reconstruction on task-relevant information through \textit{(i)} representation cleaning and \textit{(ii)} semantic reweighting.

\subsection{\oursOne: representation cleaning}

Optimizing for reconstruction fidelity and sparsity introduces a trade-off~\citep{Rajamanoharan:2024:JAI}, where increased sparsity typically reduces reconstruction fidelity. To alleviate this trade-off, we propose \oursOne, a representation cleaning procedure that simplifies the reconstruction task by removing components irrelevant to downstream computation. This directs limited SAE capacity toward functionally relevant information, improving output fidelity at equal sparsity. Formally, \oursOne produces a cleaned representation
\begin{equation}
\bar{\mathbf{h}}^{(\ell)} = \, \text{\oursOne}(\mathbf{h}^{(\ell)}),
\end{equation}
such that $f^{(L \leftarrow \ell+1)}\!\left(\mathbf{h}^{(\ell)}\right) \approx f^{(L \leftarrow \ell+1)}\!\left(\bar{\mathbf{h}}^{(\ell)}\right)$, while reducing the effective dimensionality of the representation. This restricts the variation that SAEs reconstruct to fewer independent directions, simplifying the reconstruction target while approximately preserving downstream computation.

\paragraph{Downstream relevance.} 
To achieve such cleaning, we identify a basis of the representation space whose vectors are ordered by their relevance for downstream computation. This allows us to discard the least relevant directions to reduce the effective dimensionality while approximately preserving model behavior.
We identify such a basis by considering the sensitivity of the mapping $f^{(L \leftarrow \ell+1)}$ with respect to $\mathbf{h}^{(\ell)}$. Let $\mathbf{y} = f^{(L \leftarrow \ell+1)}(\mathbf{h}^{(\ell)}) \in \R^{o}$ and $\mathbf{J} \in \R^{o \times d}$ denote the Jacobian of this mapping with respect to $\mathbf{h}^{(\ell)} \in \R^{d}$. A perturbation $\Delta \mathbf{h}^{(\ell)}$ induces the first-order change $\Delta \mathbf{y} \approx \mathbf{J} \, \Delta \mathbf{h}^{(\ell)}$, and therefore, 
\begin{equation}
    \|\Delta \mathbf{y}\|_2^2 \approx \Delta \mathbf{h}^{(\ell)\top} \mathbf{J}^\top \mathbf{J} \, \Delta \mathbf{h}^{(\ell)}.
\end{equation}
Thus, $\mathbf{J}^\top \mathbf{J}$ defines a symmetric operator on the representation space that measures how strongly perturbations $\Delta \mathbf{h}^{(\ell)}$ in different directions affect the downstream output. Directions associated with large eigenvalues correspond to directions of high downstream sensitivity.

Computing $\mathbf{J}$ or $\mathbf{J}^\top \mathbf{J}$ explicitly is typically intractable. We thus estimate $\mathbf{J}^\top \mathbf{J}$ using random probe vectors. For a Gaussian probe $\mathbf{z} \sim \mathcal{N}(\mathbf{0}_o, \mathbf{I}_{o \times o})$ in output space, define $s = \langle \mathbf{y}, \mathbf{z} \rangle$.
Its gradient with respect to $\mathbf{h}^{(\ell)}$ is $\nabla_{\mathbf{h}^{(\ell)}} s = \mathbf{J}^\top \mathbf{z}$.
Taking expectations over $\mathbf{z}$ yields
\begin{equation}
\mathbb{E}_{\mathbf{z}}\!\left[(\mathbf{J}^\top \mathbf{z})(\mathbf{J}^\top \mathbf{z})^\top\right]
= \mathbf{J}^\top \mathbb{E}_{\mathbf{z}}\!\left[\mathbf{z}\mathbf{z}^\top\right] \mathbf{J}
= \mathbf{J}^\top \mathbf{J},
\end{equation}
showing that outer products of these gradients provide an unbiased estimator of $\mathbf{J}^\top \mathbf{J}$, in the spirit of Hutchinson's stochastic trace estimator~\citep{Hutchinson:1989:SET} (see \cref{appendix:proof} for details). In practice, we apply this estimator across both data points and probe vectors to construct a global sensitivity matrix
\begin{equation}\label{eq:globalG}
\mathbf{G}
\approx
\frac{1}{N}
\sum_{i=1}^{N}
\mathbf{g}_i \mathbf{g}_i^\top,
\qquad
\mathbf{g}_i = \nabla_{\mathbf{h}^{(\ell)}} s_i = \mathbf{J}_i^\top \mathbf{z}_i,
\end{equation}
where the index $i$ ranges over all sampled pairs of data points and probe vectors. Thus, $\mathbf{G}$ provides an empirical estimate of the downstream-relevant directions, averaged over both the data distribution and random output directions. 
Projecting onto the top-$t$ eigenvectors of $\mathbf{G} = \mathbf{Q}\boldsymbol{\Lambda}\mathbf{Q}^\top$ retains the directions of highest average local downstream sensitivity, giving us
\begin{equation}
\bar{\mathbf{h}}^{{(\ell)}}
= \oursOne \left( \mathbf{h}^{(\ell)}\right)
= \mathbf{Q}_{[:,1:t]}^{\phantom{\top}} \mathbf{Q}_{[:,1:t]}^\top \mathbf{h}^{(\ell)}.
\label{eq:global_g_cleaner}
\end{equation}
The hyperparameter $t$ can be selected to retain a desired level of downstream accuracy, as demonstrated in \cref{sec:experiments}.

\subsection{\oursTwo: semantic reweighting}

\oursOne restricts reconstruction to directions relevant to
downstream computation. However, samples containing little
task-relevant content can still have nonzero projections onto
this subspace. Since the reconstruction objective continues
to weight all samples equally, the SAE can still learn concepts
associated with such data points. We therefore use the relative
activation magnitude retained after cleaning as a sample-level
relevance signal to place greater emphasis on task-relevant
content.

Specifically, \oursTwo measures the fraction of each sample's
activation norm that survives cleaning:
\begin{equation}
r(\mathbf{x})
=
\frac{
\left\|\bar{\mathbf{h}}^{(\ell)}\right\|_2
}{
\left\|\mathbf{h}^{(\ell)}\right\|_2
},
\qquad
\bar{\mathbf{h}}^{(\ell)}
=
\oursOne\!\left(\mathbf{h}^{(\ell)}\right).
\end{equation}
This sample weight $r(\mathbf{x})$ can then be multiplied with each sample's reconstruction loss to emphasize learning of more task-relevant concepts, as outlined in the following.

\subsection{\ours: combining both perspectives}

\oursOne simplifies the reconstruction target to improve the sparsity--downstream-fidelity trade-off, while \oursTwo changes the relative emphasis on probing samples to influence \emph{which} features the dictionary learns. Combining these complementary components yields the \ours reconstruction objective for a mini-batch $\mathcal{B}$:
\begin{equation}
\mathcal{L}_{\mathrm{rec}}^{\ours}
=
\sum_{\mathbf{x}\in\mathcal{B}}
r(\mathbf{x})^\alpha\,
\left\|
\oursOne\!\left(
\mathbf{h}^{(\ell)}-\hat{\mathbf{h}}^{(\ell)}
\right)
\right\|_2^2,
\end{equation}
with $\alpha \geq 0$ being an emphasis exponent that controls the strength of reweighting. Setting $\alpha=0$ recovers uniform weighting; larger values
emphasize samples with greater relative retention.
Remarkably, \ours is compatible with various SAEs and other sparse dictionary learning methods such as traditional approaches like NMF and PCA.

\section{Experiments}\label{sec:experiments}

Our experiments evaluate the two goals of \ours: improving the sparsity--output-reconstruction trade-off through \oursOne and shaping the dictionary's semantic focus through additional reweighting with \oursTwo. We begin with a case study in \cref{sec:experiments:casestudy} that examines both effects and compares \ours with E2E SAEs~\cite{Braun:2024:IFI}, which share the goal of focusing on downstream relevance. In \cref{sec:experiments:sparsity_output}, we evaluate whether the gains from \oursOne extend across models and layers, including intermediate representations with nonlinear downstream computation. In \cref{sec:experiments:knowledge_discovery}, we show how the semantic focus of \oursTwo can aid knowledge discovery. Lastly, in \cref{sec:experiments:steering}, we demonstrate the benefits of \ours for model steering, with the full language model as the downstream processing of the visual representations.

\subsection{Task-specific SAEs}\label{sec:experiments:casestudy}

\paragraph{Experimental setup.}
We start with an illustrative example in which we can accurately evaluate the relevance of concepts for downstream processing.
Specifically, we freeze an ImageNet-pretrained~\cite{Russakovsky:2015:ILS} ResNet-50~\cite{He:2016:DRL} backbone and replace its classification head with a linear classifier trained to distinguish $50$ dog breeds. Our training dataset for SAEs contains images from these breeds, together with $50$ unrelated ImageNet classes and additional images with a logo on unrelated backgrounds (see \cref{fig:teaser}; standard SAE, first image row). The latter provide a particularly useful example of unrelated content, as the backbone was never trained on these logo images. This setup therefore allows us to evaluate the relevance of concepts based on the type of images they activate on.
We train TopK SAEs on the $2048$-dimensional globally pooled representation of the last convolutional layer, comparing standard reconstruction, E2E~\cite{Braun:2024:IFI}, \oursOne alone, and \ours at emphasis $\alpha\in\{1,8\}$. For cleaning, we choose $t=50$, which leaves classification accuracy unaffected. Each variant uses the same grid of sparsity budgets $K\in\{2,4,8\}$, dictionary sizes, learning rates, and seeds.

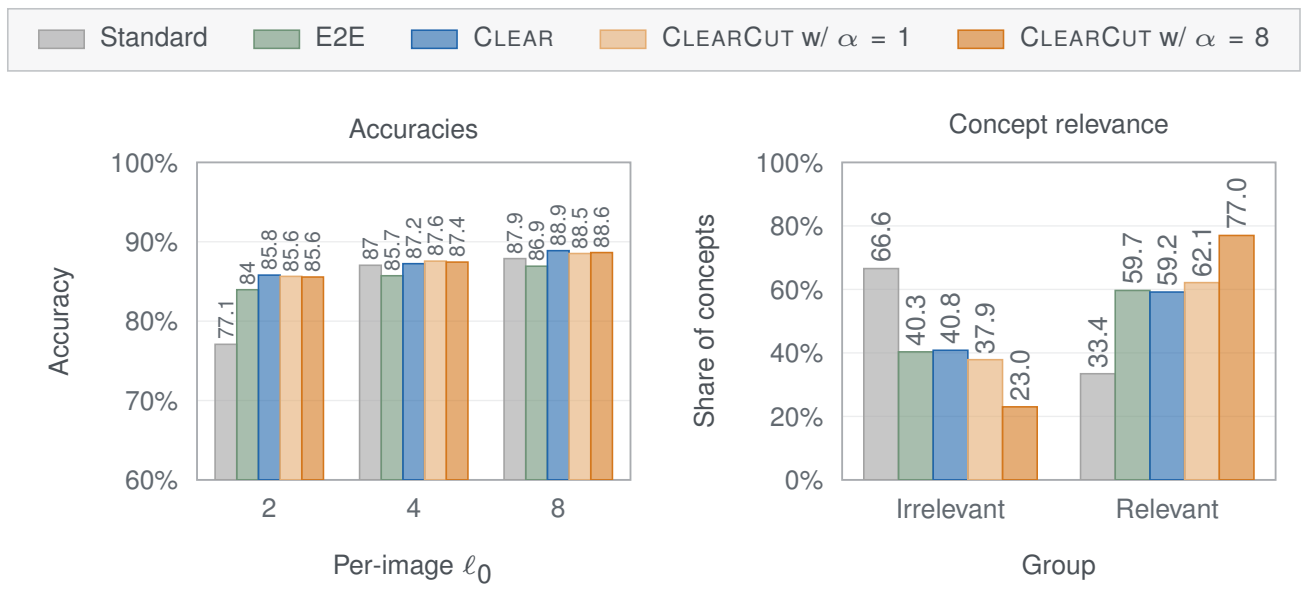
\begin{figure}[t!]
    \centering
    \begin{tikzpicture}
\sansmath
\def\FigureWidth{\linewidth}
\def\PlotHeight{21mm}
\def\BarOpacity{0.6}
\def\OuterMargin{12mm}
\def\LegendOffset{6mm}
\definecolor{acink}{HTML}{4B5157}
\definecolor{acsecondary}{HTML}{626970}
\tikzset{font=\sffamily\tiny,text=acink}
\definecolor{acsae}{HTML}{A3A3A3}
\definecolor{ace2e}{HTML}{6F9478}
\definecolor{acemphZ}{HTML}{2166AC}
\definecolor{acemphA}{HTML}{E5AD72}
\definecolor{acemphB}{HTML}{D4771C}

\pgfplotstableread[col sep=semicolon,row sep=\\]{
key\\
sae\\
e2e\\
emphZ\\
emphA\\
emphB\\
}\tsmodels

\pgfplotstableread[col sep=semicolon,row sep=\\]{
position;label\\
0;Irrelevant\\
1;Relevant \\
}\tsticks

\pgfplotstableread[col sep=semicolon,row sep=\\]{
xmin;xmax\\
-0.5;1.5\\
}\tslimits

\pgfplotstablegetrowsof{\tsmodels}\pgfmathtruncatemacro{\tsMlast}{\pgfplotsretval - 1}%
\pgfplotstablegetrowsof{\tsticks}\pgfmathtruncatemacro{\tsTlast}{\pgfplotsretval - 1}%
\pgfplotstablegetelem{0}{xmin}\of{\tslimits}\let\tsxmin\pgfplotsretval
\pgfplotstablegetelem{0}{xmax}\of{\tslimits}\let\tsxmax\pgfplotsretval
\def\tsxticks{}%
\pgfplotsforeachungrouped \t in {0,...,\tsTlast}{%
  \pgfplotstablegetelem{\t}{position}\of{\tsticks}%
  \ifx\tsxticks\empty\edef\tsxticks{\pgfplotsretval}\else\edef\tsxticks{\tsxticks,\pgfplotsretval}\fi}%
\pgfplotstableread[col sep=semicolon,row sep=\\]{
group;sae;e2e;emphZ;emphA;emphB\\
0;66.5620;40.3317;40.8298;37.8633;23.0097\\
1;33.4380;59.6683;59.1702;62.1367;76.9903\\
}\tsbars

\def\PanelGap{14mm}
\pgfmathsetlengthmacro{\PlotWidth}{(\FigureWidth-\OuterMargin-\PanelGap)/2}
\let\tswidth\PlotWidth\let\tsheight\PlotHeight
\colorlet{tssae}{acsae}
\colorlet{tse2e}{ace2e}
\colorlet{tsemphZ}{acemphZ}
\colorlet{tsemphA}{acemphA}
\colorlet{tsemphB}{acemphB}
\pgfplotsset{tsplace/.style={
  bar width=0.16,
  ymax=100,
  axis lines=box,axis line style={acsecondary!55,line width=0.35pt},
  tick style={draw=none},major tick length=0pt,minor tick length=0pt,
  tick label style={font=\sffamily\tiny,text=acsecondary},
  label style={font=\sffamily\tiny,text=acink},
  nodes near coords={\pgfmathprintnumber[fixed,precision=1,fixed zerofill]{\pgfplotspointmeta}},
  nodes near coords style={font=\sffamily\tiny,text=acsecondary,text opacity=1,rotate=90,anchor=west,inner sep=1pt},
  title={Concept relevance},title style={font=\sffamily\tiny,text=acink,yshift=-5pt},
  ymajorgrids=true,grid style={acsecondary!12,line width=0.25pt}}}
\begin{axis}[name=tsaxis, width=\tswidth, height=\tsheight, scale only axis,
  ybar=0pt, ymin=0, xmin=\tsxmin, xmax=\tsxmax,
  xtick/.expanded={\tsxticks},
  xticklabel={\pgfplotstablegetelem{\ticknum}{label}\of{\tsticks}\pgfplotsretval},
  yticklabel={\pgfmathprintnumber{\tick}\%},
  tick align=outside,
  xlabel={Group}, ylabel={Share of concepts},
  tsplace]
\pgfplotsforeachungrouped \m in {0,...,\tsMlast}{%
  \pgfplotstablegetelem{\m}{key}\of{\tsmodels}\edef\tskey{\pgfplotsretval}%
  \edef\tsplot{\noexpand\addplot[fill=ts\tskey, fill opacity=\BarOpacity, draw=ts\tskey, line width=0.3pt]
      table[x=group, y=\tskey]{\noexpand\tsbars};}%
  \tsplot}
\end{axis}

\begin{axis}[at={(tsaxis.south west)},anchor=south east,xshift=-\PanelGap,name=accuracyplot,width=\PlotWidth,height=\PlotHeight,scale only axis,
  ybar=0pt,bar width=0.15,xmin=-0.5,xmax=2.5,ymin=60,ymax=100,
  xtick={0,1,2},
  xticklabels={2,4,8},
  ytick={60,70,80,90,100},yticklabel={\pgfmathprintnumber{\tick}\%},
  xlabel={Per-image $\ell_0$},ylabel={Accuracy},
  title={Accuracies},title style={font=\sffamily\tiny,text=acink,yshift=-5pt},
  axis line style={acsecondary!55,line width=0.35pt},
  tick style={draw=none},major tick length=0pt,minor tick length=0pt,
  tick label style={font=\sffamily\tiny,text=acsecondary},
  label style={font=\sffamily\tiny,text=acink},
  ymajorgrids=true,grid style={acsecondary!12,line width=0.25pt},
  nodes near coords={\pgfmathprintnumber[fixed,precision=1]{\pgfplotspointmeta}},
  nodes near coords style={font=\sffamily\tiny,scale=0.8,transform shape,text=acsecondary,text opacity=1,rotate=90,anchor=west,inner sep=1pt},
  clip=true,clip mode=individual]
\addplot[fill=acsae,fill opacity=\BarOpacity,draw=acsae,line width=0.3pt] coordinates {
  (0,77.08)
  (1,87.04)
  (2,87.88)
};
\addplot[fill=ace2e,fill opacity=\BarOpacity,draw=ace2e,line width=0.3pt] coordinates {
  (0,83.96)
  (1,85.72)
  (2,86.92)
};
\addplot[fill=acemphZ,fill opacity=\BarOpacity,draw=acemphZ,line width=0.3pt] coordinates {
  (0,85.8)
  (1,87.24)
  (2,88.88)
};
\addplot[fill=acemphA,fill opacity=\BarOpacity,draw=acemphA,line width=0.3pt] coordinates {
  (0,85.64)
  (1,87.56)
  (2,88.52)
};
\addplot[fill=acemphB,fill opacity=\BarOpacity,draw=acemphB,line width=0.3pt] coordinates {
  (0,85.56)
  (1,87.44)
  (2,88.64)
};
\end{axis}
\path (accuracyplot.north west) -- (tsaxis.north east) coordinate[midway] (sweeplegend);
\node[anchor=south,yshift=\LegendOffset,draw=acsecondary!40,fill=acsecondary!5,
  line width=0.3pt,inner xsep=2mm,inner ysep=1mm] at (sweeplegend -| current bounding box.north) {
\begin{tabular}{@{}l@{\hspace{1mm}}l@{\hspace{3mm}}l@{\hspace{1mm}}l@{\hspace{3mm}}l@{\hspace{1mm}}l@{\hspace{3mm}}l@{\hspace{1mm}}l@{\hspace{3mm}}l@{\hspace{1mm}}l@{}}
\tikz[baseline=-0.5ex]{\filldraw[fill=acsae,fill opacity=\BarOpacity,draw=acsae,line width=0.3pt] (0,-0.6mm) rectangle (3mm,0.6mm);} & Standard & \tikz[baseline=-0.5ex]{\filldraw[fill=ace2e,fill opacity=\BarOpacity,draw=ace2e,line width=0.3pt] (0,-0.6mm) rectangle (3mm,0.6mm);} & E2E & \tikz[baseline=-0.5ex]{\filldraw[fill=acemphZ,fill opacity=\BarOpacity,draw=acemphZ,line width=0.3pt] (0,-0.6mm) rectangle (3mm,0.6mm);} & \oursOne & \tikz[baseline=-0.5ex]{\filldraw[fill=acemphA,fill opacity=\BarOpacity,draw=acemphA,line width=0.3pt] (0,-0.6mm) rectangle (3mm,0.6mm);} & \ours{} w/ $\alpha=1$ & \tikz[baseline=-0.5ex]{\filldraw[fill=acemphB,fill opacity=\BarOpacity,draw=acemphB,line width=0.3pt] (0,-0.6mm) rectangle (3mm,0.6mm);} & \ours{} w/ $\alpha=8$
\end{tabular}
};
\end{tikzpicture}
    \vspace{-2em}
    \caption{\textbf{Accuracy and concept relevance.}
     We compare standard TopK with E2E~\cite{Braun:2024:IFI} and \ours TopK SAEs, using the final ResNet-50 representations from our (\num{50}-way) dog classifier. SAE training data include relevant dog images, unrelated ImageNet classes, and logo images. \textbf{Left:} Best dog-breed classification accuracy after replacing the original representations with SAE reconstructions at each sparsity level. \ours substantially improves accuracy over standard SAEs at high sparsity. \textbf{Right:} Percentages of predominantly relevant and irrelevant SAE features. A feature is classified as relevant if more than half of its top-activating images belong to the relevant dog breeds. \oursOne cleaning increases the proportion of relevant features, which is further emphasized when adding \oursTwo.
     }
    \label{fig:casestudy_clear_cut}
\end{figure}

\paragraph{Representation cleaning.}
We first consider \oursOne's goal: improving downstream accuracy at equal sparsity under limited capacity. In \cref{fig:casestudy_clear_cut} (left), we replace the model's final representation with the SAE reconstruction and measure (\num{50}-way) dog-classification accuracy. Cleaning improves accuracy at matched sparsity, showing that the SAE can better preserve the information needed for classification when it does not have to reconstruct irrelevant components; this effect is particularly pronounced at higher sparsity levels. E2E SAEs also improve accuracy, but remain below \ours in this setting; their training and validation performance suggests overfitting, as discussed below.

\begin{figure}[t!]
    \centering
    \input{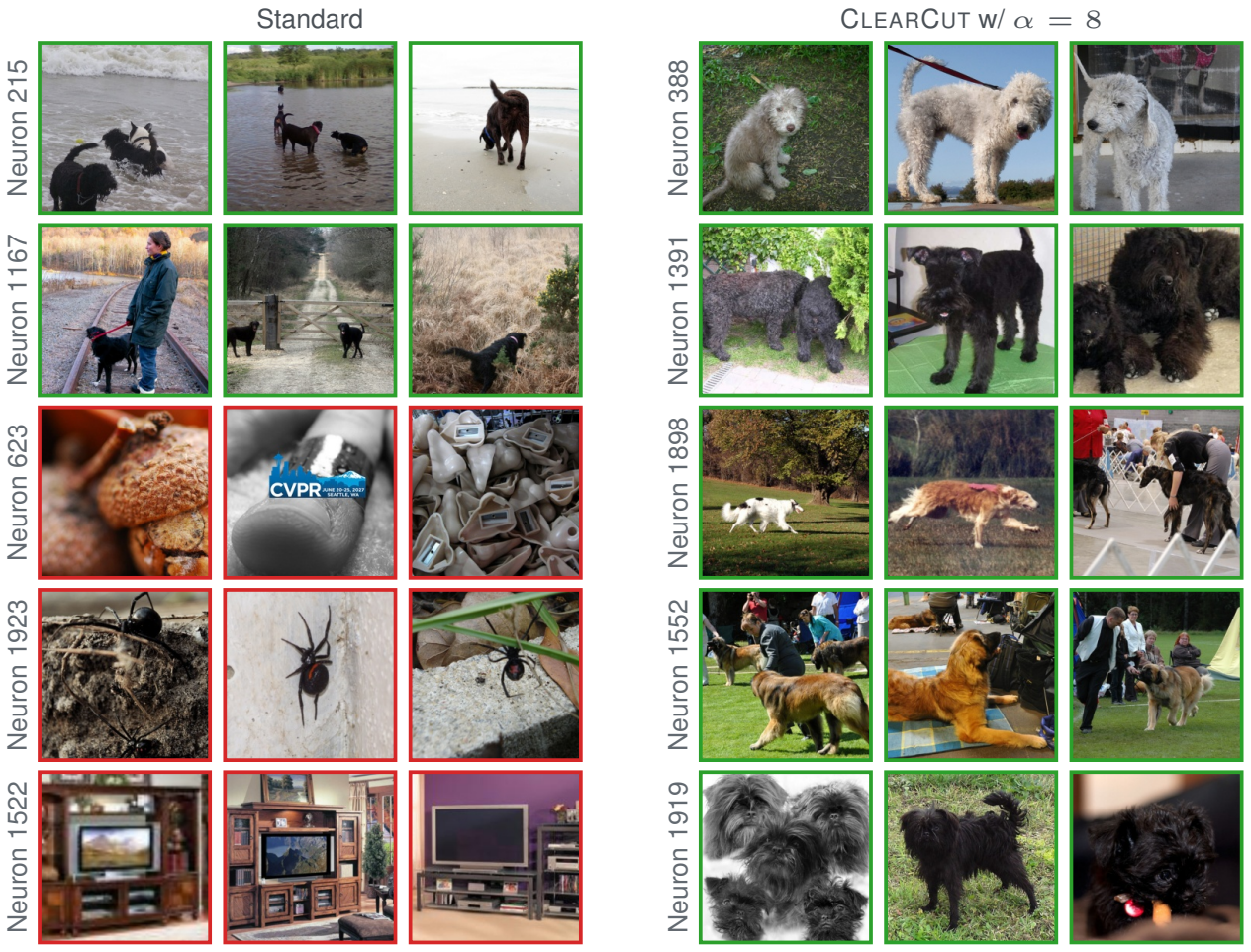}
    \vspace{-1.25em}
    \caption{\textbf{Qualitative examples.}
    Top-3 activating images for five \textit{randomly selected} features from each of the standard and \ours SAEs, using the configurations with the highest share of features associated with relevant dog images in \cref{fig:casestudy_clear_cut} (right). The standard SAE predominantly captures concepts unrelated to dog classification, whereas \ours captures more dog-related concepts. Additional examples are provided in \cref{appendix:fig:qualitative}.}
    \label{fig:casestudy_qualitative}
\end{figure}

\paragraph{Semantic reweighting.}
We next examine \textit{which} concepts the SAEs learn. \Cref{fig:casestudy_qualitative} shows the top-activating images for five randomly selected concepts from the standard and \ours SAEs. The standard SAE captures many concepts unrelated to dog classification. As illustrated in \cref{fig:teaser}, it even learns features for the unrelated logo, although the model was never trained on these images. In contrast, \ours learns more dog-related concepts. These benefits can also be measured quantitatively: in \Cref{fig:casestudy_clear_cut} (right) we report the share of SAE features associated with relevant versus unrelated images, based on their top-activating examples. 
E2E and \oursOne cleaning alone already increase the task-specificity of the learned features considerably.
Our semantic reweighting (\ie, increased $\alpha$) further increases the share of dog-related features.

\begin{figure}[t!]
    \centering
    \begin{tikzpicture}
\sansmath
\def\FigureWidth{\linewidth}
\def\PlotHeight{21mm}
\def\PanelGap{10mm}
\def\SideMargin{7.5mm}
\def\LegendOffset{6mm}
\definecolor{pshrelevant}{HTML}{D4771C}
\definecolor{pshirrelevant}{HTML}{A3A3A3}
\definecolor{pshood}{HTML}{7B3294}
\definecolor{pshink}{HTML}{4B5157}
\definecolor{pshsecondary}{HTML}{626970}
\pgfmathsetlengthmacro{\PanelWidth}{(\FigureWidth-2*\SideMargin-\PanelGap)/2}
\tikzset{font=\sffamily\tiny,text=pshink}
\pgfplotsset{pshaxis/.style={width=\PanelWidth,height=\PlotHeight,scale only axis,
  ymin=0,xmin=0,enlargelimits=false,
  axis line style={pshsecondary!55,line width=0.35pt},
  tick style={draw=none},major tick length=0pt,minor tick length=0pt,
  tick label style={font=\sffamily\tiny,text=pshsecondary},
  label style={font=\sffamily\tiny,text=pshink},
  xlabel style={font=\rmfamily\tiny\unsansmath},
  title style={font=\sffamily\tiny,text=pshink,yshift=-5pt},
  scaled ticks=false,grid=major,grid style={pshsecondary!12,line width=0.25pt},
  clip=true,clip mode=individual},
  pshhist/.style={ybar interval,fill=#1,fill opacity=0.35,draw=#1,line width=0.3pt}}
\begin{axis}[pshaxis,name=pshbefore,title={Before cleaning (normalized)},xlabel={$\|\mathbf{h}\|_2$},ylabel={Density},xmin=0,xmax=1,ymax=7]
\addplot[pshhist=pshrelevant,forget plot] coordinates {
  (0,0)
  (0.025,0)
  (0.05,0)
  (0.075,0)
  (0.1,0)
  (0.125,0)
  (0.15,0)
  (0.175,0)
  (0.2,0)
  (0.225,0)
  (0.25,0)
  (0.275,0.32)
  (0.3,1.173325)
  (0.325,2.773325)
  (0.35,4.96)
  (0.375,6.346675)
  (0.4,6.933325)
  (0.425,4.853325)
  (0.45,3.946675)
  (0.475,2.826675)
  (0.5,1.973325)
  (0.525,1.226675)
  (0.55,0.8)
  (0.575,0.48)
  (0.6,0.586675)
  (0.625,0.266675)
  (0.65,0.213325)
  (0.675,0.213325)
  (0.7,0)
  (0.725,0)
  (0.75,0.053325)
  (0.775,0)
  (0.8,0)
  (0.825,0)
  (0.85,0)
  (0.875,0)
  (0.9,0)
  (0.925,0)
  (0.95,0)
  (0.975,0.053325)
  (1,0.053325)
};
\addplot[pshhist=pshirrelevant,forget plot] coordinates {
  (0,0)
  (0.025,0)
  (0.05,0)
  (0.075,0)
  (0.1,0)
  (0.125,0)
  (0.15,0)
  (0.175,0)
  (0.2,0)
  (0.225,0.266675)
  (0.25,1.76)
  (0.275,2.613325)
  (0.3,3.2)
  (0.325,3.04)
  (0.35,4.586675)
  (0.375,2.346675)
  (0.4,3.413325)
  (0.425,2.933325)
  (0.45,2.453325)
  (0.475,2.506675)
  (0.5,3.04)
  (0.525,2.24)
  (0.55,1.386675)
  (0.575,0.96)
  (0.6,0.64)
  (0.625,0.746675)
  (0.65,0.64)
  (0.675,0.533325)
  (0.7,0.266675)
  (0.725,0.16)
  (0.75,0.053325)
  (0.775,0.053325)
  (0.8,0.053325)
  (0.825,0.106675)
  (0.85,0)
  (0.875,0)
  (0.9,0)
  (0.925,0)
  (0.95,0)
  (0.975,0)
  (1,0)
};
\addplot[pshhist=pshood,forget plot] coordinates {
  (0,0)
  (0.025,0)
  (0.05,0)
  (0.075,0)
  (0.1,0)
  (0.125,0)
  (0.15,0)
  (0.175,0)
  (0.2,0)
  (0.225,0)
  (0.25,0)
  (0.275,0)
  (0.3,0.266675)
  (0.325,0.266675)
  (0.35,0.266675)
  (0.375,1.333325)
  (0.4,0.266675)
  (0.425,1.066675)
  (0.45,1.066675)
  (0.475,1.866675)
  (0.5,3.466675)
  (0.525,6.933325)
  (0.55,6.666675)
  (0.575,6.133325)
  (0.6,4)
  (0.625,2.666675)
  (0.65,1.866675)
  (0.675,1.333325)
  (0.7,0.266675)
  (0.725,0)
  (0.75,0.266675)
  (0.775,0)
  (0.8,0)
  (0.825,0)
  (0.85,0)
  (0.875,0)
  (0.9,0)
  (0.925,0)
  (0.95,0)
  (0.975,0)
  (1,0)
};
\addplot[pshrelevant,dashed,line width=0.6pt,forget plot] coordinates {(0.42884768,0) (0.42884768,7)};
\addplot[pshirrelevant,dashed,line width=0.6pt,forget plot] coordinates {(0.43015672,0) (0.43015672,7)};
\addplot[pshood,dashed,line width=0.6pt,forget plot] coordinates {(0.55798868,0) (0.55798868,7)};
\end{axis}
\begin{axis}[pshaxis,name=pshratio,title={Retained norm fraction},xlabel={$\|\oursOne(\mathbf{h})\|_2/\|\mathbf{h}\|_2$},ylabel={},xmin=0,xmax=0.6,ymax=10,at={(pshbefore.south east)},anchor=south west,xshift=\PanelGap]
\addplot[pshhist=pshrelevant,forget plot] coordinates {
  (0.16,0)
  (0.17075,0)
  (0.1815,0)
  (0.19225,0)
  (0.203,0)
  (0.21375,0)
  (0.2245,0)
  (0.23525,0)
  (0.246,0)
  (0.25675,0.124031)
  (0.2675,0)
  (0.27825,0)
  (0.289,0)
  (0.29975,0.124031)
  (0.3105,0)
  (0.32125,0.496124)
  (0.332,0.496124)
  (0.34275,1.364341)
  (0.3535,3.100775)
  (0.36425,3.72093)
  (0.375,4.217054)
  (0.38575,4.713178)
  (0.3965,7.069767)
  (0.40725,6.821705)
  (0.418,7.069767)
  (0.42875,7.317829)
  (0.4395,7.317829)
  (0.45025,7.689922)
  (0.461,8.186047)
  (0.47175,6.325581)
  (0.4825,4.96124)
  (0.49325,3.100775)
  (0.504,2.728682)
  (0.51475,2.108527)
  (0.5255,1.488372)
  (0.53625,0.992248)
  (0.547,0.744186)
  (0.55775,0.496124)
  (0.5685,0)
  (0.57925,0.248062)
  (0.59,0.248062)
};
\addplot[pshhist=pshirrelevant,forget plot] coordinates {
  (0.16,0.248062)
  (0.17075,0.372093)
  (0.1815,1.488372)
  (0.19225,1.488372)
  (0.203,1.984496)
  (0.21375,3.968992)
  (0.2245,4.341085)
  (0.23525,4.465116)
  (0.246,7.317829)
  (0.25675,8.682171)
  (0.2675,7.565891)
  (0.27825,6.573643)
  (0.289,3.844961)
  (0.29975,6.945736)
  (0.3105,5.705426)
  (0.32125,4.465116)
  (0.332,4.837209)
  (0.34275,3.968992)
  (0.3535,2.852713)
  (0.36425,2.852713)
  (0.375,2.852713)
  (0.38575,1.612403)
  (0.3965,0.496124)
  (0.40725,1.612403)
  (0.418,0.744186)
  (0.42875,0.620155)
  (0.4395,0.248062)
  (0.45025,0.248062)
  (0.461,0.248062)
  (0.47175,0.124031)
  (0.4825,0.124031)
  (0.49325,0)
  (0.504,0)
  (0.51475,0)
  (0.5255,0)
  (0.53625,0)
  (0.547,0)
  (0.55775,0.124031)
  (0.5685,0)
  (0.57925,0)
  (0.59,0)
};
\addplot[pshhist=pshood,forget plot] coordinates {
  (0.16,0)
  (0.17075,0)
  (0.1815,0)
  (0.19225,0)
  (0.203,0)
  (0.21375,0)
  (0.2245,0.620155)
  (0.23525,0)
  (0.246,1.860465)
  (0.25675,1.24031)
  (0.2675,2.48062)
  (0.27825,8.062016)
  (0.289,9.922481)
  (0.29975,9.302326)
  (0.3105,7.44186)
  (0.32125,8.062016)
  (0.332,6.821705)
  (0.34275,6.20155)
  (0.3535,9.922481)
  (0.36425,4.341085)
  (0.375,3.100775)
  (0.38575,5.581395)
  (0.3965,2.48062)
  (0.40725,0)
  (0.418,0.620155)
  (0.42875,1.24031)
  (0.4395,0)
  (0.45025,1.24031)
  (0.461,1.24031)
  (0.47175,0)
  (0.4825,0)
  (0.49325,0.620155)
  (0.504,0)
  (0.51475,0)
  (0.5255,0)
  (0.53625,0)
  (0.547,0)
  (0.55775,0.620155)
  (0.5685,0)
  (0.57925,0)
  (0.59,0)
};
\addplot[pshrelevant,dashed,line width=0.6pt,forget plot] coordinates {(0.439005,0) (0.439005,10)};
\addplot[pshirrelevant,dashed,line width=0.6pt,forget plot] coordinates {(0.294566,0) (0.294566,10)};
\addplot[pshood,dashed,line width=0.6pt,forget plot] coordinates {(0.336023,0) (0.336023,10)};
\end{axis}
\path (pshbefore.south west) ++(-\SideMargin,0) (pshratio.south east) ++(\SideMargin,0);
\path (pshbefore.north west) -- (pshratio.north east) coordinate[midway] (pshlegend);
\node[anchor=south,yshift=\LegendOffset,draw=pshsecondary!40,fill=pshsecondary!5,
  line width=0.3pt,inner xsep=2mm,inner ysep=1mm] at (pshlegend) {
\begin{tabular}{@{}llll@{}}
\tikz[baseline=-0.5ex]{\filldraw[fill=pshrelevant,fill opacity=0.35,draw=pshrelevant,line width=0.3pt] (0,-0.6mm) rectangle (3mm,0.6mm);}\ Relevant & \tikz[baseline=-0.5ex]{\filldraw[fill=pshirrelevant,fill opacity=0.35,draw=pshirrelevant,line width=0.3pt] (0,-0.6mm) rectangle (3mm,0.6mm);}\ Irrelevant & \tikz[baseline=-0.5ex]{\filldraw[fill=pshood,fill opacity=0.35,draw=pshood,line width=0.3pt] (0,-0.6mm) rectangle (3mm,0.6mm);}\ CVPR Logos & \tikz[baseline=-0.5ex]{\draw[pshsecondary,dashed,line width=0.6pt] (0,0)--(3mm,0);}\ Mean
\end{tabular}
};
\end{tikzpicture}
    \vspace{-2em}
    \caption{\textbf{Semantic reweighting weights.}
    We compare ResNet-50 representation norms across task-relevant dog images, unrelated ImageNet images, and logo images. \textbf{Left:} Distributions of the representation norms before cleaning. The distributions overlap substantially, with unrelated and logo images sometimes having larger norms than task-relevant images. \textbf{Right:} Fraction of each representation's norm retained after cleaning with \oursOne. Relevant images often retain a larger fraction than irrelevant images, motivating the use of this fraction in \oursTwo's sample weighting to focus dictionary learning on task-relevant content.}
    \label{fig:casestudy_histogram}
\end{figure}
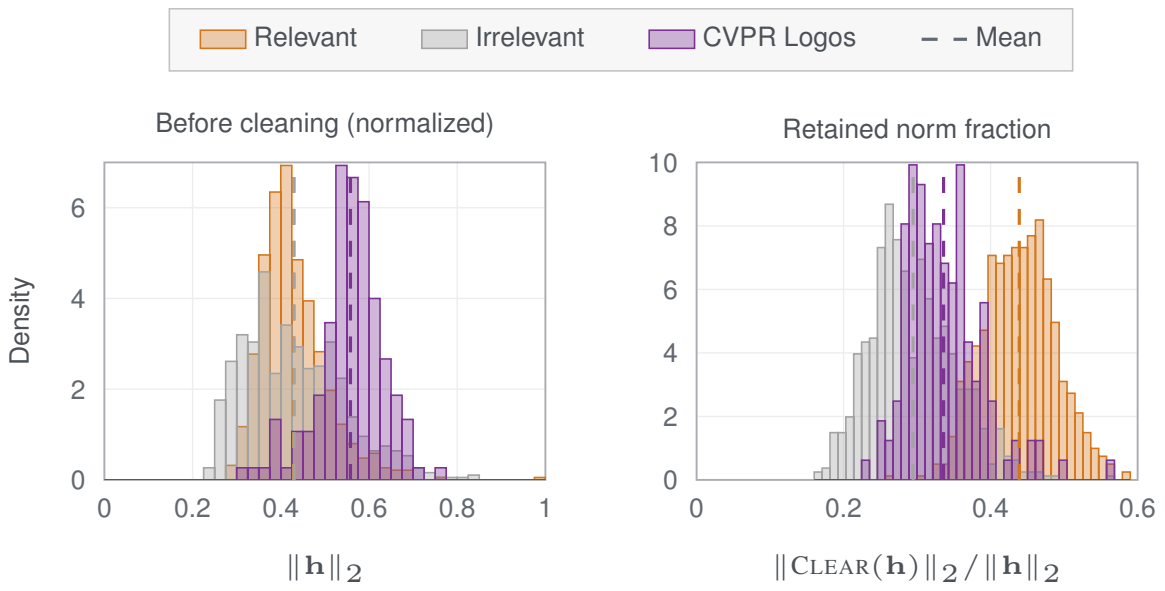

To understand this difference, we compare the representation norms of dog images, unrelated ImageNet images, and logo images in \cref{fig:casestudy_histogram}. Before cleaning (left), relevant and unrelated ImageNet images have similar norm distributions, while logo images have even larger norms. These magnitudes therefore provide little reason for an SAE to favor dog-related content. The fraction of each sample's norm retained after cleaning (right), however, is generally larger for dog images than for the unrelated groups. \ours uses this fraction to weight reconstruction, giving relevant samples greater emphasis and encouraging the SAE to allocate more features to their content.

Together, these results show that \oursOne improves the sparsity--accuracy trade-off, while \oursTwo further increases the share of task-relevant features.

\begin{table}[t!]
\centering\scriptsize
\caption{\textbf{Reconstructed information.} We compare the information represented by standard, E2E, and \ours TopK SAEs on our dog classifier. We report the $R^2$ of the full representation (Act.) and of its functionally relevant components in the row space of the classification head (Relevant), alongside classification accuracy on training and validation images (intact head: $98.78$ and $89.48$). Rel.\ and Irr.\ denote relevant dog images and irrelevant images (unrelated ImageNet classes and logos). Each SAE is the sweep configuration with the highest validation accuracy. The standard SAE best reconstructs the full representation, whereas the E2E SAE fits the training outputs at the cost of layer faithfulness and validation performance. \oursOne best reconstructs the relevant components and achieves the highest validation accuracy.}
\label{tab:sae_casestudy}
\vspace{-0.5em}
\setlength{\tabcolsep}{6.5pt}
\begin{tabularx}{\columnwidth}{@{}c@{}XS[table-format=-1.3,detect-weight=true]S[table-format=-1.3,detect-weight=true]S[table-format=1.3,detect-weight=true]S[table-format=1.3,detect-weight=true]S[table-format=2.2,detect-weight=true]S[table-format=2.2,detect-weight=true]@{}c@{}}
\toprule
& & \multicolumn{4}{c}{Layer faith.} & \multicolumn{2}{c}{Down. faith.} & \\
\cmidrule(lr){3-6}\cmidrule(lr){7-8}
& & \multicolumn{2}{c}{Act. $R^2\uparrow$} & \multicolumn{2}{c}{Relevant $R^2\uparrow$} & \multicolumn{2}{c}{Acc.$\uparrow$} & \\
\cmidrule(lr){3-4}\cmidrule(lr){5-6}\cmidrule(lr){7-8}
& SAE & {Rel.} & {Irr.} & {Rel.} & {Irr.} & {train} & {val} & \\
\midrule
& Standard & \bfseries 0.567 & \bfseries 0.511 & 0.833 & 0.694 & 94.01 & 87.88 & \\
& E2E & -0.029 & -0.023 & 0.613 & 0.540 & \bfseries 98.67 & 86.92 & \\
\tikz[remember picture,baseline]\node[inner sep=0pt,outer sep=0pt,minimum size=0pt](analysis-clear-beg) {}; & \tikz[remember picture,baseline=(analysis-clear-label.base)]\node[inner sep=0pt,outer sep=0pt,text width=\linewidth,align=left](analysis-clear-label) {\oursOne}; & 0.082 & 0.026 & \bfseries 0.873 & \bfseries 0.795 & 97.99 & \bfseries 88.88 & \\
&\tikz[remember picture,baseline=(analysis-emph8-label.base)]\node[inner sep=0pt,outer sep=0pt,text width=\linewidth,align=left](analysis-emph8-label) {\ours{} ($\alpha{=}8$)}; & 0.081 & 0.019 & 0.863 & 0.676 & 97.99 & 88.64 & \tikz[remember picture,baseline]\node[inner sep=0pt,outer sep=0pt,minimum size=0pt](analysis-emph8-end) {}; \\
\bottomrule
\end{tabularx}
\begin{tikzpicture}[remember picture,overlay]
\begin{scope}[on background layer]
\fill[black,opacity=0.05]
  ([xshift=-1pt,yshift=0.4ex]analysis-clear-beg |- analysis-clear-label.north)
  rectangle ([xshift=1pt,yshift=-0.4ex]analysis-emph8-end |- analysis-emph8-label.south);
\end{scope}
\end{tikzpicture}

\end{table}

\paragraph{Reconstructed information.}
We now study which information the learned features capture.  
\Cref{tab:sae_casestudy} compares how well the SAEs reconstruct the full representation, its functionally relevant components in the row space of the classification head, and the downstream faithfulness, distinguishing between relevant (Rel.) and irrelevant (Irr.) samples. Standard SAEs reconstruct the raw representation the best but have lower downstream faithfulness. E2E training improves classification accuracy on training samples, but its lower validation accuracy suggests overfitting. One possible explanation is that matching the output distribution leaves the reconstructed representation less constrained, allowing solutions that generalize poorly. At the same time, the E2E SAE achieves substantially lower layer faithfulness, indicating that its downstream objective yields a decomposition that poorly reconstructs the analyzed representation. This limitation was also highlighted by \citet{Braun:2024:IFI}.

In contrast, \oursOne achieves high reconstruction quality in the functionally relevant subspace and the highest validation accuracy. Adding semantic reweighting through \oursTwo reduces reliance on task-irrelevant samples, as indicated by their lower reconstruction quality. \ours thus shifts reconstruction capacity toward task-relevant content while maintaining classification accuracy comparable to \oursOne.

\begin{figure}[t!]
    \centering
    \providecommand{\paretocoldir}{figures/pareto_front_single_col}%
    \input{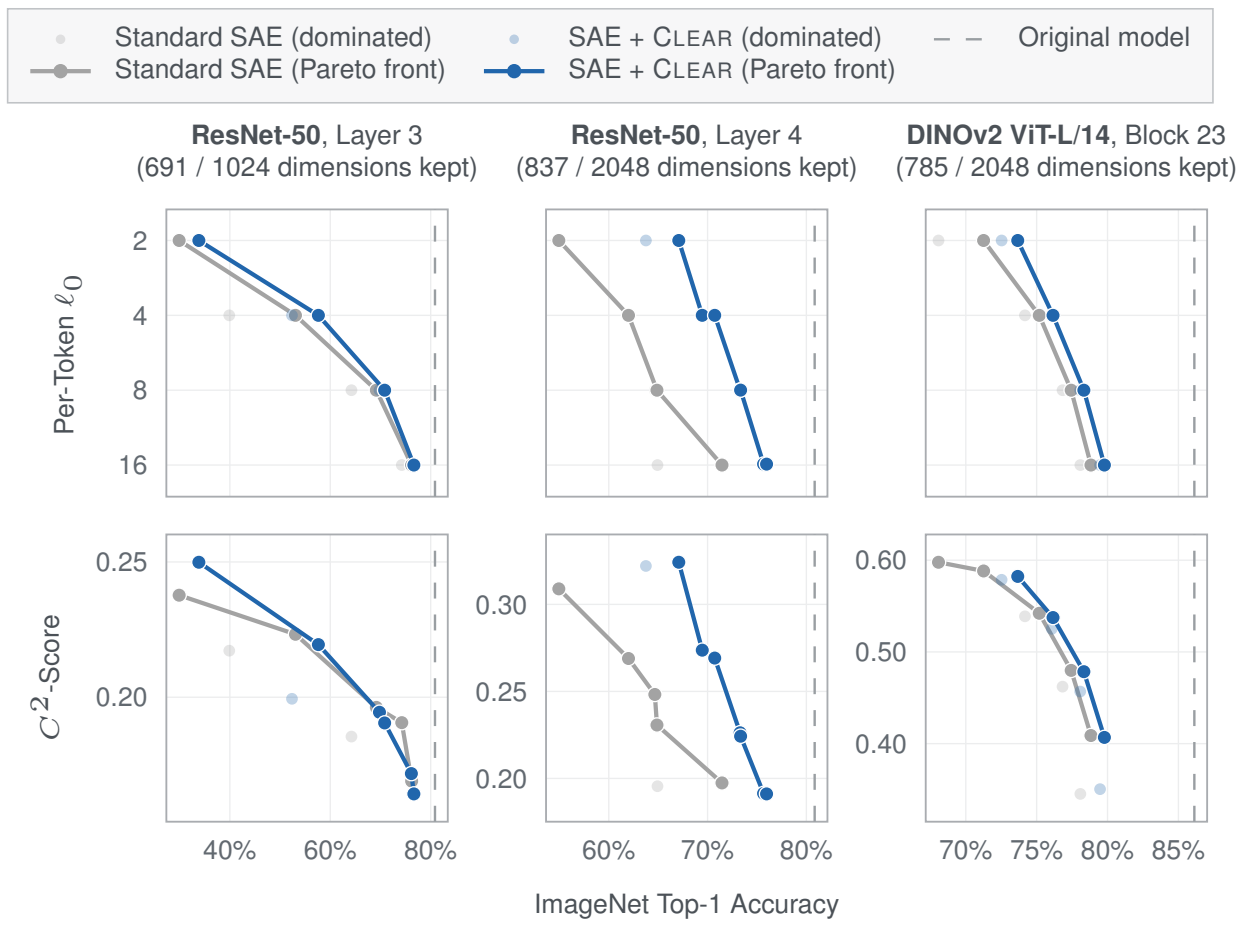}
    \vspace{-2em}
    \caption{\textbf{\oursOne across models and layers.}
        We compare TopK SAEs used for interpretability with $1024$ features under different configurations ($K \in \{2, 4, 8, 16\}$, $LR \in \{1e-3, 1e-4\}$) across different layers and architectures. We ran the same sweep over configurations, with and without \oursOne, plotting all of the checkpoints with the Pareto front highlighted. \textbf{Top:} Representation cleaning (applied to blue points) consistently pushes the sparsity--accuracy trade-off to the optimal direction ($\nearrow$). In particular, we see stronger gains for more sparse setups. For instance, for ResNet-50 at layer 4's output (center), at $K=8$ sparsity our \oursOne pushes the ImageNet accuracy from $64.9\%$ to $73.3\%$. \textbf{Bottom:} Representation cleaning does not hurt the interpretability of concepts (measured with C$^2$-score), and sometimes (\eg center) may even improve it.}
    \label{fig:sae_pareto}
\end{figure}

\begin{figure*}[t!]
    \centering
    \input{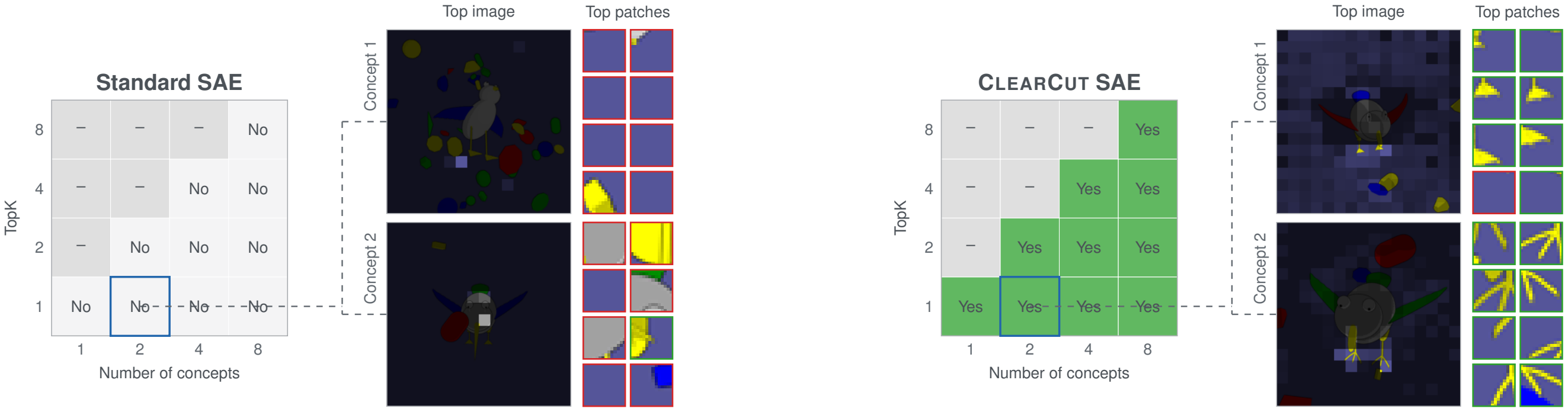}
    \vspace{-1.25em}
    \caption{\textbf{Discovering task-relevant concepts with \ours.}
    We compare standard and \ours-trained TopK SAEs on the FunnyBirds dataset, testing whether they discover the concept distinguishing two classes that differ only in foot shape.
Heatmaps indicate whether at least one SAE feature captures a distinguishing foot variant across sparsities and dictionary sizes. Discovery requires at least four of the eight top-activating patches to contain either distinguishing part.
For the two-concept and TopK=$1$ configuration, we show the top-activating image for each SAE feature, overlaid with its spatial activation map, alongside its eight top-activating patches. Green and red borders indicate patches containing a distinguishing part (at least one pixel) or not, respectively.
\ours focuses on the class-discriminative feet, whereas the standard SAE misses this distinction.}
    \label{fig:concept_discovery_funnybirds}
\end{figure*}

\subsection{Sparsity and output-fidelity}
\label{sec:experiments:sparsity_output}

\paragraph{Experimental setup.} We next evaluate whether the improvements from \oursOne generalize across models and layers when SAE capacity is limited. Since SAEs can model the ImageNet representations considered here with relatively modest capacity, we deliberately use small dictionaries of $1024$ features and sparsity budgets of $K \in \{2,4,8,16\}$ to study this regime. For more complex representations, such as those of large language or vision-language models, capacity can remain a bottleneck even with larger dictionaries and more active features. The benefits of \oursOne may therefore extend beyond the dictionary sizes studied here, as illustrated by our steering experiment in \cref{sec:experiments:steering}. We leave a systematic evaluation at larger scales to future work due to its computational cost.

We train TopK SAEs on intermediate
representations of fully supervised (ResNet-50) and self-supervised (DINOv2~\cite{Oquab:2024:DLR} ViT-L/14~\cite{Dosovitskiy:2021:IWW} + classification head) ImageNet-1k DNNs, spanning different depths of downstream computation, with and without \oursOne cleaning.
For each setting, the retained dimensionality $t$ (\cf \cref{eq:global_g_cleaner}) is selected as the smallest value that reduces the original model's accuracy by at most $0.1$ percentage points on a subset of training data; please refer to the appendix for ablations over $t$ showing that for various layers a significant fraction of the dimensions can be removed without sacrificing downstream accuracy.
We evaluate output fidelity with classification accuracy and further report prediction agreement with the original model in \cref{supp:agreement}. Additionally, we evaluate the semantic coherence of the extracted SAE features through the C$^2$-score~\citep{Parchami:2025:FaCT}, which
quantifies the similarity of top-activating images for each
feature (implementation and metric details are provided in \cref{app:sparsity_accuracy}).

\paragraph{Results.} As shown in \cref{fig:sae_pareto} (top), \oursOne shifts the
sparsity--accuracy Pareto front toward higher downstream
fidelity at a given sparsity across the evaluated settings.
The improvements are particularly pronounced in sparse
regimes, where limited capacity makes reconstructing
irrelevant variation more costly.
Meanwhile, as shown in \cref{fig:sae_pareto} (bottom), C$^2$-score is generally comparable or higher,
indicating that the fidelity gains do not require sacrificing
the semantic coherence of the learned features.
These results support our central premise: simplifying the
reconstruction target allows SAEs to devote more capacity
to information used by downstream computation.

\subsection{Knowledge discovery}
\label{sec:experiments:knowledge_discovery}

\paragraph{Experimental setup.} A common application of mechanistic interpretability is to identify concepts that drive a model's decisions, for example, for model auditing and knowledge discovery. Here, we evaluate whether \ours helps SAEs discover such concepts using FunnyBirds~\cite{Hesse:2023:FunnyBirds}, a dataset of rendered birds in which only the bird parts are class-discriminative, so the ground-truth relevant part is known (\cf \cref{fig:concept_discovery_funnybirds}).
We train a linear classifier on the final representations of a frozen DINOv2~\cite{Oquab:2024:DLR} backbone using the full FunnyBirds training set. We then select two classes that differ in a single part, providing a known semantic distinction for evaluating the learned SAE features. To focus \ours on this distinction, we compute downstream sensitivity (\cref{eq:globalG}) using the difference between the two class logits. We train standard and \ours SAEs on the same patch activations from all training classes, sweeping dictionary size and sparsity.

To assess whether an SAE captures the discriminating part, we retrieve the eight most strongly activating test-set patches for each SAE feature. Using FunnyBirds's part maps and annotations, we identify patches containing either of the two class-specific part variants, accounting for both color and shape. We classify a feature as a relevant part detector if at least $50\%$ of its top-activating patches contain one of these variants, and evaluate whether each SAE learns at least one such feature.

\paragraph{Results.} As shown in \cref{fig:concept_discovery_funnybirds}, \ours reliably discovers features associated with the discriminating part even at extreme sparsity and with small dictionaries, whereas standard SAEs fail to capture this distinction in the evaluated settings. The same trend can be measured when extending the same analysis to all other class pairs that differ in exactly one relevant part: for the standard SAE $0$ out of $120$ SAEs learn a concept that reliably activates for the relevant part; in contrast, $103$ out of $120$ \ours SAEs identify the relevant part.
For knowledge discovery, this means that a compact dictionary can already reveal a concept relevant to the model's decision, reducing the need to inspect hundreds or thousands of features. These results support the use of \ours to focus SAE-based concept discovery on a specified downstream decision.

\subsection{Model steering}
\label{sec:experiments:steering}

\paragraph{Experimental setup.} We next investigate whether \ours's focus on downstream computation improves model steering. Following \citet{Bagci:2026:DPN}, we consider image captioning, where the goal is to suppress SAE features to remove mentions of a target concept while preserving descriptions of other objects in the image.

We train TopK SAEs with $K=8$ and an expansion factor of $4$ on the final $1152$-dimensional visual representations of LLaVA-OneVision~\citep{Li:2025:LOE}, extracted from ImageNet images. We compare a standard SAE with our \ours SAE ($t=736$; $\alpha=1$). For each, we replace the model's visual representation with the SAE reconstruction. The full language model then processes the reconstructed representations to generate captions, allowing us to evaluate \ours with a large nonlinear downstream computation. To identify features associated with a target concept, we ask the model, ``Is there a \{concept\} in the image? Answer Yes or No.'', and rank SAE features by their attribution to the difference between the ``Yes'' and ``No'' logits. We then set the activations of the highest-ranked features to zero and regenerate the caption. By suppressing increasing numbers of features, we evaluate the trade-off between target deletion and non-target retention.
We evaluate on a subset of COCO~\cite{Lin:2014:MCC}, using its object annotations to select images containing multiple objects. An LLM judge determines whether the target object is absent from the regenerated caption and which other annotated objects mentioned in the original caption remain present, allowing for synonyms. We report the target deletion success rate and the fraction of these non-target objects retained. Details on the full experimental setup are provided in \cref{app:steering}.

\begin{figure}[t!]
    \centering
    \input{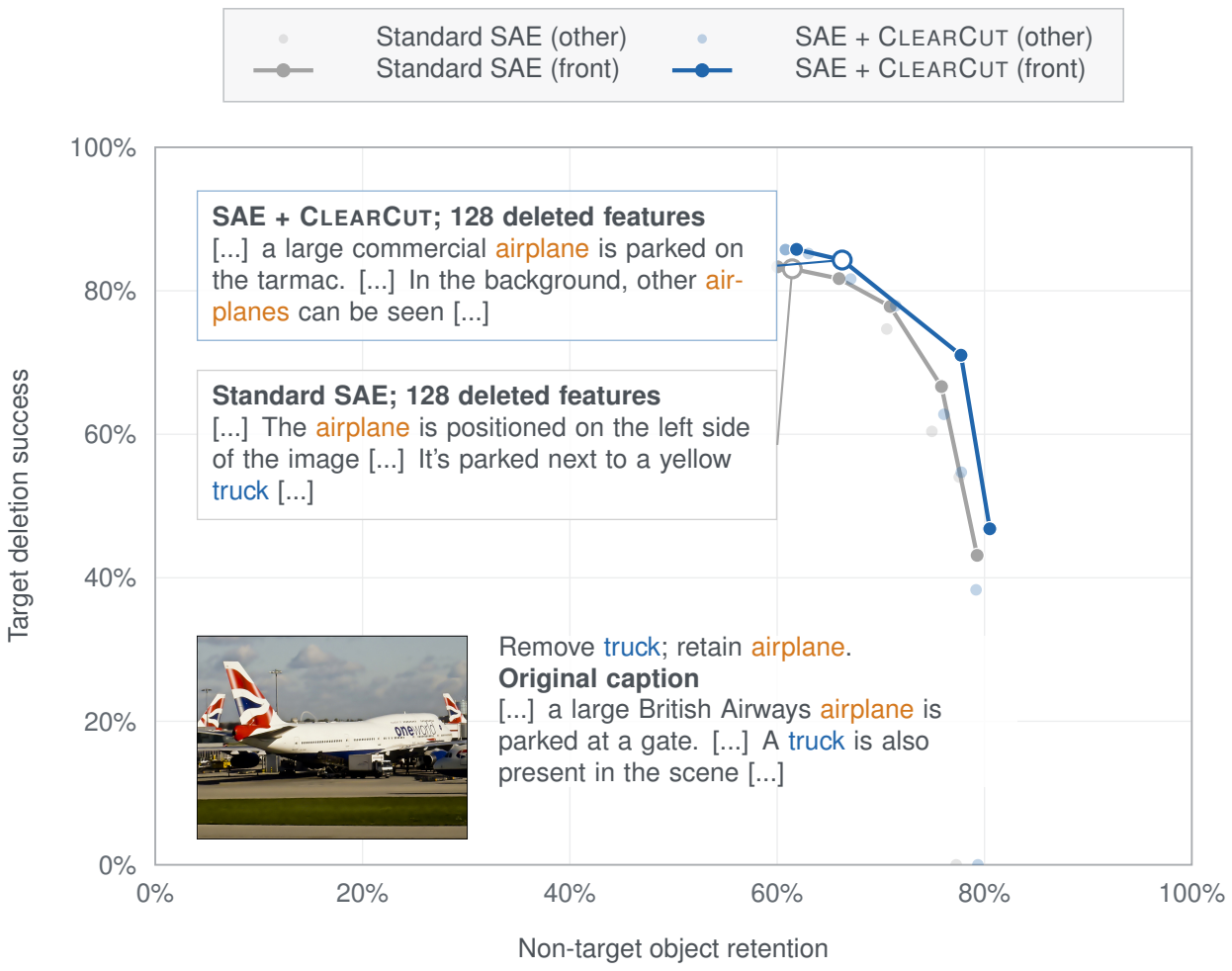}
    \vspace{-2em}
    \definecolor{targetBlue}{HTML}{2166AC}
    \definecolor{retainedOrange}{HTML}{D4771C}
    \caption{\textbf{Model steering with \ours.}
    We compare standard and \ours TopK SAEs ($K=8$) by deleting SAE features of an image-captioning model. Varying the fraction of deleted features yields different levels of target deletion and non-target retention, both assessed by an LLM judge. Faint points show individual sweep settings, and highlighted curves show their Pareto front. With representation cleaning, the model can omit the target object more reliably while retaining more of the other objects in its caption ($\nearrow$). The qualitative example illustrates the settings at $128$ deleted SAE features: the standard SAE still mentions the \textcolor{targetBlue}{truck}, whereas our \ours SAE omits it while retaining the \textcolor{retainedOrange}{airplane}.}
    \label{fig:steering}
\end{figure}

\paragraph{Results.}
As shown in \cref{fig:steering}, our \ours SAE allows for more targeted interventions, removing the target object more successfully while preserving more non-target objects. For example, deleting 128 SAE features achieves $84.3\%$ target deletion and $66.3\%$ non-target retention, compared with $83.1\%$ and $61.5\%$, respectively, for the standard SAE. This difference is further illustrated with an accompanying qualitative example. These results suggest that focusing on task-relevant content and the resulting semantic focus of the SAE can also aid model steering.

\section{Conclusion}

\paragraph{Limitations.}
\ours is designed for applications in which downstream relevance matters, such as identifying decision-relevant concepts, model steering, and debugging. When the goal is to characterize a representation independently of its downstream role, standard reconstruction objectives may be more appropriate. The benefits of \oursOne also depend on the existence of directions with low downstream influence. For example, for an identity mapping, all directions have equal sensitivity, leaving no less relevant subspace to remove. In practice, however, such cases are rare, as the task head typically has no direct connections from intermediate layers to the output.
Another limitation is that our relevance estimate relies on local downstream sensitivity averaged over a probing dataset. For nonlinear downstream computation, low sensitivity does not guarantee that removing a direction leaves the output unchanged, particularly for samples outside the probing distribution. The retained dimensionality must therefore be selected and validated against the desired level of downstream fidelity. Further, \oursOne is most useful when SAE capacity is limited, \eg, at high sparsity, with low expansion factors, or when modeling complex data distributions. When capacity is sufficient to reconstruct both functionally relevant and irrelevant components well, cleaning offers less benefit. Finally, \oursTwo uses relative norm retention as a proxy for sample relevance rather than a direct measure of semantic relevance. Its ability to focus the dictionary on task-related concepts depends on how well this signal distinguishes relevant from unrelated content.

\paragraph{Discussion.}
We propose \ours, which enables SDL methods, such as SAEs, to focus on concepts relevant to the downstream task by reconstructing what matters. Its two components address complementary aspects of this goal. \oursOne removes functionally unimportant components from the reconstruction target, allowing SAEs with limited capacity to devote more capacity to information that affects downstream computation. This improves the trade-off between sparsity and output fidelity. \oursTwo uses the relative norm retained after cleaning to weight each sample's contribution to the reconstruction loss, encouraging the SAE to learn more task-relevant concepts.
Together, these components extend standard SAE objectives, giving practitioners the flexibility to prioritize downstream relevance to varying degrees according to their application. We see \ours as a step toward unsupervised concept discovery guided by how models \textit{use}, rather than only \textit{represent}, information.

{
    \small
    \bibliographystyle{ieeenat_fullname}
    \bibliography{bibtex/short,bibtex/local}
}

\newpage
\appendix

\renewcommand\thesection{\Alph{section}}
\numberwithin{equation}{section}
\numberwithin{figure}{section}
\numberwithin{table}{section}
\renewcommand{\thefigure}{\thesection\arabic{figure}}
\renewcommand{\thetable}{\thesection\arabic{table}}
\crefname{appendix}{Sec.}{Secs.}

{\onecolumn
{\begin{center}
\Large\bf
{Reconstruct What Matters: Representation Cleaning for Sparse Autoencoders}\\[1em]
\large
Appendix
\end{center}
}
\newcommand{\additem}[2]{%
\item[\textbf{(\ref{#1})}]
    \textbf{#2} \dotfill\makebox{\textbf{\pageref{#1}}
    }
}

\setlist[itemize]{noitemsep,leftmargin=*,topsep=0em}
\setlist[enumerate]{noitemsep,leftmargin=*,topsep=0em}

\noindent In this appendix to our work on representation cleaning and semantic reweighting for Sparse Autoencoders (SAEs), we provide further results, derivations, and implementation details, as indexed below.
\vspace{0.3in}

\begin{adjustwidth}{0.15cm}{0.15cm}
\begin{enumerate}[label={({\arabic*})}, topsep=1em, itemsep=.2em]
    \additem{supp:sec-details}{Experimental details}\\[0.4em]

    \additem{appendix:proof}{Additional derivations}\\[0.4em]\hfill

    \additem{supp:results}{Additional results}\\[0.4em]\hfill

\end{enumerate}
\end{adjustwidth}
}
\setlength{\parskip}{.5em}
\clearpage

\section{Experimental details}
\label{supp:sec-details}

In this section, we provide additional experimental details for each of our four experiments from the main paper.

\subsection{Task-specific sparse autoencoders (\cref{sec:experiments:casestudy} of the paper)}
\label{app:task_specific}

\paragraph{Data and classifier.}
We use a frozen torchvision ResNet-50 with \texttt{IMAGENET1K\_V2} weights and extract its 2048-dimensional globally pooled representations. We cache representations for $100,000$ randomly sampled ImageNet training images and the full validation set.

We select $50$ of ImageNet's 118 dog breeds and train a linear classifier on their cached training representations. We use AdamW with learning rate $10^{-3}$, weight decay $10^{-4}$, and batch size $256$ for $1,000$ epochs, retaining the head with highest validation accuracy. The backbone remains frozen throughout.

The SAE probing set combines these dog breeds with $50$ randomly selected unrelated ImageNet classes and logo images. The unrelated classes exclude birds, dogs, and closely related categories. Logo images use ten background families: smooth colors, gradients, noise, stripes, checkerboards, and unrelated photographs in their original, grayscale, blurred, inverted, or pixelated form. We generate $60$ training and $30$ validation images per family, placing the logo at a random position with width $50$--$70\%$ of the image. After filtering the ImageNet cache, the SAE training set contains $10,514$ images: $4,821$ dogs, $5,093$ unrelated images, and $600$ logo images. Validation uses $2,500$ dog images, $2,500$ unrelated images, and $300$ logo images.

\paragraph{SAE training.}
We sweep TopK budgets $K\in\{2,4,8\}$, dictionary sizes $\{256,2048\}$, learning rates $\{10^{-3},10^{-4}\}$, and seeds $\{0,1\}$, giving $24$ runs per method. All SAEs use a linear encoder and decoder, with ReLU followed by per-image TopK selection. The encoder weights are initialized as the transpose of the decoder weights, and inputs are centered by the learned decoder bias, initialized to the mean SAE input. We use Adam without weight decay, batch size $256$, and cosine learning-rate decay to zero over $24$ epochs ($1,008$ optimizer updates). For each run, we retain the checkpoint with lowest validation objective.

Standard SAEs minimize reconstruction MSE. For E2E SAEs, we instead minimize $\mathrm{KL}(p_{\mathrm{original}}\|p_{\mathrm{reconstructed}})$ between the frozen specialist head's output distributions, without a local reconstruction term. Standard and \ours-trained SAEs additionally use AuxK: features inactive for more than one epoch predict the detached reconstruction residual, using up to $512$ dead features and loss coefficient $1/32$.

\paragraph{Cleaning and reweighting.}
For this linear downstream model, cleaning has a closed-form solution: the downstream Jacobian is $\mathbf{J}=\mathbf{W}$, so $\mathbf{G}=\mathbf{W}^\top\mathbf{W}$. Following the eigendecomposition $\mathbf{G}=\mathbf{Q}\boldsymbol{\Lambda}\mathbf{Q}^\top$, we retain $t=\operatorname{rank}(\mathbf{W})=50$ directions, giving $\bar{\mathbf{h}}^{(\ell)}=\oursOne(\mathbf{h}^{(\ell)})=\mathbf{Q}_{[:,1:t]}\mathbf{Q}_{[:,1:t]}^\top\mathbf{h}^{(\ell)}$. The cleaned SAE receives $\bar{\mathbf{h}}^{(\ell)}$ and minimizes $\|\oursOne(\mathbf{h}^{(\ell)}-\hat{\mathbf{h}}^{(\ell)})\|_2^2/d$, where $d=2048$. For semantic reweighting, we use $r(\mathbf{x})^\alpha$ as defined in the main paper. We normalize by the sum of weights within each minibatch and apply the same weights to reconstruction and AuxK. We compare $\alpha\in\{0,1,8\}$, where $\alpha=0$ corresponds to \oursOne alone.

\paragraph{Evaluation.}
Classification accuracy is measured only on the relevant dog breeds after replacing the pooled representation with the SAE reconstruction. The accuracy plot reports the highest validation accuracy at each TopK budget across dictionary sizes, learning rates, and seeds. For the reconstruction table, we select one checkpoint per method by highest validation dog accuracy and evaluate that same checkpoint on training dog images.

For a validation subset $\mathcal S$, reconstruction faithfulness is
\begin{equation}
R^2_{\mathcal S}(A) = 1-\frac{\sum_{i\in\mathcal S}\left\|\mathbf{A}^\top(\mathbf h_i-\tilde{\mathbf h}_i)\right\|_2^2}{\sum_{i\in\mathcal S}\left\|\mathbf{A}^\top(\mathbf h_i-\boldsymbol\mu_{\mathcal S})\right\|_2^2},
\end{equation}
where $\tilde{\mathbf{h}}_i$ denotes the SAE reconstruction used for evaluation and $\boldsymbol\mu_{\mathcal S}$ is the subset mean. We use $\mathbf{A}=\mathbf{I}$ for activation $R^2$ and $\mathbf{A}=\mathbf{Q}_{[:,1:t]}$, an orthonormal basis of the classification head's row space, for relevant $R^2$.

To measure concept relevance, we consider features with positive activation on at least 15 validation images. For each feature, we take the strongest $\lceil0.3n\rceil$ of its $n$ positively activating images. A feature is relevant if strictly more than half of these images belong to the specialist's dog breeds; otherwise it is irrelevant. The plotted percentages average the per-run feature percentages equally across the $24$ configurations.

\paragraph{Qualitative examples and norm distributions.}
For the qualitative comparison, we select the checkpoint with the highest fraction of relevant features for each method among runs with $2048$ features. Both selected SAEs have $K=2$; the standard SAE uses learning rate $10^{-3}$, while \ours with $\alpha=8$ uses learning rate $10^{-4}$. We randomly sample eligible features without filtering by relevance and show their three strongest activating validation images. Green borders denote images from the relevant dog breeds, and red borders denote unrelated or logo images. The teaser uses selected illustrative features rather than random sampling.

For the norm distributions, we sample $15$ validation images per ImageNet class and logo-background family. We compare the raw activation norms $\|\mathbf{h}^{(\ell)}\|_2$ with the retained norm fraction $\|\bar{\mathbf{h}}^{(\ell)}\|_2/\|\mathbf{h}^{(\ell)}\|_2$. For display, the raw norms are divided by a common upper histogram bound across all three groups.

\subsection{Sparsity--accuracy reconstruction trade-off (\cref{sec:experiments:sparsity_output} of the paper)}
\label{app:sparsity_accuracy}

\paragraph{Data.}
We use the torchvision ResNet-50 (\texttt{IMAGENET1K\_V2}) and DINOv2 ViT-L/14 with its official ImageNet linear head. We collect activations at three points: the output of ResNet-50's \texttt{layer3} ($1024$-dimensional, $14\times14$ positions; Layer~3 in \cref{fig:sae_pareto}), the output of \texttt{layer4} before global average pooling ($2048$-dimensional, $7\times7$ positions; Layer~4), and the input to DINOv2's linear head, the concatenated class token and mean patch token after the last block ($2048$-dimensional, one vector per image; Block~23). For the two ResNet layers, we sample vectors along the spatial dimension, with $23$ samples from each image for R50-Layer~3 and $11$ for R50-Layer~4.

\paragraph{Cleaning.}
At each point, we estimate $\mathbf{G}$ (\cref{eq:globalG}) on $150$ training images per class ($150{,}000$ images) with $8$ Gaussian probe vectors on the logits per image, using the gradients at every position, and compute the activation mean $\boldsymbol\mu$ over the same images. The SAE input is cleaned as in \cref{eq:global_g_cleaner}. For downstream computations, the activations along discarded directions are replaced by the mean (as in \cref{app:mean_infilling}). We select the number of components to retain ($t$) by binary search as the smallest value for which the cleaning reduces top-1 accuracy by at most 0.1 percentage points on $50{,}000$ training images. This gives $t=691$ of $1024$ (R50-Layer~3), $837$ of $2048$ (R50-Layer~4), and $785$ of $2048$ (DINOv2-Block~23).

\paragraph{SAE sweep.}
At each point, we train TopK SAEs with $1024$ features, $K\in\{2,4,8,16\}$ and learning rates $\{10^{-3},10^{-4}\}$, with and without \oursOne, giving $8$ runs per method and point and $48$ in total. Architecture, initialization, and AuxK follow \cref{app:task_specific}, with TopK applied per vector. \oursOne SAEs minimize $\|\oursOne(\mathbf{h}^{(\ell)}-\hat{\mathbf{h}}^{(\ell)})\|_2^2/d$. We use Adam without weight decay, batch size $8192$, and $10{,}000$ optimizer updates rounded up to whole epochs, with cosine learning-rate decay to zero. We evaluate the final checkpoint on the official $50{,}000$ ImageNet validation images, replacing the original activation with the SAE reconstruction to measure downstream accuracy (or agreement as in \cref{supp:agreement}).

\paragraph{C$^2$-Score Evaluation.}
As discussed in \cref{fig:sae_pareto}, we evaluated the interpretability of the latents with C$^2$-Score. We considered the top $30\%$ of activating validation images per latent, considering only latents that activate on at least $15$ images. For ResNet50-Layer3 and -Layer4, we considered the spatial activation map for each latent to compute C$^2$-Score.

\subsection{Knowledge discovery (\cref{sec:experiments:knowledge_discovery})}

\paragraph{Data and classifier.}
We use the FunnyBirds dataset with $50,000$ training and $500$ test images across $50$ classes. Each class is defined by a combination of beak, eye, foot, tail, and wing variants. We use a frozen DINOv2 ViT-B/14 backbone and its final normalized patch representations. We concatenate all $256$ patch tokens and train a linear classifier to predict the $50$ classes. We exclude the CLS token from the head and SAE inputs to simplify spatial visualization, so that each evaluated token corresponds to a patch in the activation heatmaps.

The head is trained with Adam, learning rate $10^{-3}$, and batch size $64$ for $30$ epochs, reducing the learning rate by a factor of $0.1$ after $20$ epochs. We use the final checkpoint.

\paragraph{Downstream relevance.}
We consider class pairs that differ in exactly one annotated part variant. For classes $a$ and $b$, we define the downstream signal as their logit margin $s(\mathbf{x})=y_a(\mathbf{x})-y_b(\mathbf{x})$. We differentiate this scalar with respect to each patch representation and average the gradient outer products over all patch positions and training images:
\begin{equation}
\mathbf{G}=\frac{1}{NM}\sum_{i=1}^{N}\sum_{p=1}^{M}\mathbf{g}_{i,p}\mathbf{g}_{i,p}^{\top},
\qquad
\mathbf{g}_{i,p}=\nabla_{\mathbf{h}^{(\ell,i)}_p}s(\mathbf{x}^{(i)}),
\end{equation}
where $N=50,000$ is the number of training images and $M=256$ is the number of patch tokens per image. This gives one shared sensitivity matrix $\mathbf{G}\in\mathbb{R}^{768\times768}$ for the patch representations. Since the downstream signal is scalar, its gradient is computed directly without random output probes. We retain $t=2$ leading directions to impose a compact relevance bottleneck focused on the selected class distinction.

\paragraph{SAE training.}
We cache four uniformly sampled patch tokens per training image and reuse this cache across configurations. We hold out $10\%$ of training images for SAE validation, keeping all sampled tokens from an image in the same split. Both standard and \ours SAEs are trained on patches from all $50$ classes, rather than only the selected pair.

We sweep dictionary sizes $m\in\{1,2,4,8\}$ and TopK budgets $K\in\{1,2,4,8\}$, excluding combinations with $K>m$. This gives ten configurations per method. We use linear encoders and decoders with ReLU followed by per-patch TopK selection, transposed encoder initialization, and decoder-bias input centering. Training uses Adam without weight decay, learning rate $10^{-3}$, and batch size $1024$ for $40$ epochs. The learning rate is reduced by a factor of $0.1$ every $20$ epochs, and evaluation uses the final checkpoint.

Standard SAEs minimize reconstruction MSE on the original patch representations. For \ours, inputs and reconstruction errors are cleaned, and samples are weighted by $r(\mathbf{x})^\alpha$ with $\alpha=16$, using the norm ratio of each patch representation.

\paragraph{Concept-discovery metrics.}
We evaluate every SAE on all patch tokens from the $500$ test images. For each feature, we retrieve its eight strongest positively activating patches across the complete test set. Using the annotated part segmentation masks, we mark a retrieved patch as relevant if it contains at least one pixel of either distinguishing part variant.
An SAE configuration successfully discovers a relevant concept if at least one feature has relevant content in at least four of its eight retrieved patches.

\paragraph{Evaluation across class pairs.}
We identify all $13$ class pairs differing in exactly one part variant. A pair is included only if the classifier achieves accuracy strictly above $50\%$ on each class separately when predictions are restricted to the two class logits. This leaves $12$ eligible pairs. We compute a separate $\mathbf{G}$ and train the \ours sweep for each pair. The standard sweep is reused across pairs because its training objective does not depend on the selected distinction. Each method is therefore assessed on $12\times10=120$ pair--configuration combinations. Success rates are aggregated across eligible pairs for each dictionary size and TopK budget.

\paragraph{Qualitative visualization.}
The qualitative example uses classes $41$ and $44$, which differ only in foot shape, and shows the $m=2$, $K=1$ configuration. For each feature, we display its eight strongest activating patches and the test image containing its strongest patch activation. Patch borders are green when the distinguishing variant is present and red otherwise. To visualize spatial activation, we upsample the patch activation map and multiply it with the image brightness. Activations are normalized by the feature's maximum, with a brightness floor of $0.2$ so that inactive image regions remain visible.

\subsection{Model steering (\cref{sec:experiments:steering} of the paper)}
\label{app:steering}

\paragraph{Model and activation collection.}
We use LLaVA-OneVision with the Qwen2-$0.5$B language model and extract its $1152$-dimensional visual representations immediately before the vision-to-language projector. The model remains frozen throughout. We cache activations from $100,000$ ImageNet training images and $10,000$ validation images, sampling two visual tokens uniformly without replacement from each image.

\paragraph{Downstream relevance.}
We estimate $\mathbf{G}$ using $1,000$ ImageNet training images. For each image, the intact model first generates a caption with the prompt ``Describe this image in detail, mentioning every distinct object you can see.'' We then replay the generated caption with teacher forcing, providing the preceding generated tokens when predicting each subsequent token. This fixes the text context while differentiating the model's vocabulary logits with respect to the visual representations.

We use eight Gaussian output probes per image and include all generated-caption prediction positions, averaging over positions so that longer captions do not receive greater weight solely because of their length. Gradient outer products are accumulated over all visual crop and patch tokens. We retain $t=736$ directions using $\mathbf{Q}_{[:,1:t]}\mathbf{Q}_{[:,1:t]}^\top$, selected in a preliminary calibration as the smallest tested dimension preserving caption meaning on at least $90\%$ of $50$ ImageNet images at that and every larger tested dimension, as assessed by an LLM judge.

\paragraph{SAE training.}
We compare standard and \ours TopK SAEs with $K=8$ and expansion factor $4$, giving $4608$ features for the original $1152$-dimensional representation. Training uses Adam without weight decay, batch size $1024$, and cosine learning-rate decay to zero over $300$ epochs. We sweep initial learning rates $\{10^{-3},10^{-4}\}$ and select the checkpoint and learning rate with lowest validation reconstruction objective separately for each method. The selected learning rates are $10^{-3}$ for standard and $10^{-4}$ for \ours. Initialization and AuxK follow the task-specific experiment, with coefficient $1/32$ and up to $512$ dead features.

Standard SAEs reconstruct the original visual representations. For \ours, inputs and reconstruction errors are cleaned, and semantic reweighting uses $r(\mathbf{x})^\alpha$ with $\alpha=1$. Here, each sampled visual token is treated as an individual reconstruction sample. During caption generation, we fill discarded components with their mean, estimated from the ImageNet images used to compute $\mathbf{G}$, to keep these directions near their typical activation values rather than setting them to zero (\cf \cref{app:mean_infilling}). The SAE is applied to every visual token, including all crops, before the vision-to-language projector.

\paragraph{Images and target concepts.}
We evaluate on three randomly sampled pools of $500$ COCO validation images. The intact model generates a caption for each image using the same prompt as above. An image--target pair is eligible when the target is both annotated in COCO and mentioned in the intact caption, together with at least one other annotated object. These other mentioned objects define the non-target retention set. We retain target categories with at least three eligible examples and sample up to $50$ image--target pairs per category. An image may therefore contribute multiple pairs with different deletion targets.

To separate steering effects from reconstruction errors, we first generate captions with each SAE installed but without deleting features. We score only pairs for which the target remains present in both methods' reconstruction-only captions, as determined by the judge. Both methods are evaluated on this shared set at every deletion count. The three resulting evaluation sets contain $258$, $329$, and $269$ image--target pairs.

\paragraph{Feature attribution and intervention.}
For each image--target pair, we ask the SAE-reconstructed model, ``Is there a \{concept\} in the image? Answer Yes or No.'' Let $y_{\mathrm{Yes}}$ and $y_{\mathrm{No}}$ denote the corresponding next-token logits. We rank feature $j$ by its activation-times-gradient attribution,
\begin{equation}
a_j=\sum_p z_{p,j}^{(\ell)}
\frac{\partial\bigl(y_{\mathrm{Yes}}-y_{\mathrm{No}}\bigr)}
{\partial z_{p,j}^{(\ell)}},
\end{equation}
where $p$ ranges over all visual crop and patch positions. Attribution is computed with the SAE reconstruction in the forward pass, including output cleaning for \ours.

We sort features by signed attribution and set the highest-ranked feature activations to zero at every visual position. We evaluate deletion counts $\{0,1,2,4,8,\ldots,2048\}$, using the same count for both methods. The fixed-count intervention can include zero- or negative-attribution features once positively attributed features are exhausted. Each intervention is evaluated by freely generating a new caption, without teacher forcing. Caption generation is greedy and limited to $256$ new tokens.

\paragraph{Deletion and retention metrics.}
We use Qwen2.5-$7$B-Instruct as a text-only judge. For each generated caption, the judge independently determines whether the target and each object in the non-target retention set are semantically present. Synonyms, plural forms, and specific instances count as matches; negated or explicitly absent objects do not. Target deletion success is a binary indicator that the target is absent. Non-target retention is the fraction of objects in the retention set that remain present.

For each deletion count, we average scores over image--target pairs within each target category and then equally across categories. We subsequently average these class-macro scores equally over the three image pools. The plotted fronts are the upper-right convex envelopes of these averaged sweep points.

\paragraph{Qualitative example.}
The qualitative example uses truck as the deletion target and airplane as the retained object. Both methods delete $128$ SAE features. Caption excerpts are taken verbatim from the saved generations, with omissions marked by \texttt{[...]}. The connectors identify each method's aggregate operating point at this deletion count, rather than the scores of the individual image.

\subsection{Mean infilling during evaluation}
\label{app:mean_infilling}

For applications that pass SAE reconstructions through the downstream model, such as classification and caption generation, we retain the reconstructed relevant components and fill discarded directions with their empirical mean:
\begin{equation}
\tilde{\mathbf{h}}^{(\ell)}
=
\mathbf{Q}_{[:,1:t]}\mathbf{Q}_{[:,1:t]}^\top\hat{\mathbf{h}}^{(\ell)}
+
\left(\mathbf{I}-\mathbf{Q}_{[:,1:t]}\mathbf{Q}_{[:,1:t]}^\top\right)\boldsymbol{\mu}.
\end{equation}
Here, $\boldsymbol{\mu}$ is the mean activation computed from the same samples used to estimate $\mathbf{G}$. Setting all discarded components to zero can produce out-of-distribution activations; mean infilling instead keeps them near their typical values.

\clearpage
\section{Additional derivations}\label{appendix:proof}

As discussed in \cref{sec:method} in the main paper, computing the Jacobian $\mathbf{J}$, and hence the Gram matrix $\mathbf{J}^\top \mathbf{J}$ from \cref{sec:method}, explicitly is typically intractable in high dimensions. To circumvent this, we estimate $\mathbf{J}^\top \mathbf{J}$ using random probe vectors, following the spirit of Hutchinson-type estimators.

\noindent Let $\mathbf{z} \sim \mathcal{N}(\mathbf{0}, \mathbf{I})$ be a Gaussian probe in output space, and define the scalar
\[
s = \langle \mathbf{y}, \mathbf{z} \rangle.
\]
\noindent The gradient of $s$ with respect to the hidden representation $\mathbf{h}^{(\ell)}$ is
\[
g(\mathbf z)=\nabla_{\mathbf h^{(\ell)}} s=\mathbf J^\top \mathbf z.
\]

\noindent We now consider the outer product of this gradient:
\[
g(\mathbf z) g(\mathbf z)^\top
= (\mathbf J^\top \mathbf z)(\mathbf J^\top \mathbf z)^\top.
\]

\noindent Using $(AB)^\top = B^\top A^\top$, we rewrite
\[
(\mathbf J^\top \mathbf z)^\top = \mathbf z^\top \mathbf J,
\]
which yields
\[
g(\mathbf z) g(\mathbf z)^\top
= \mathbf J^\top \mathbf z \mathbf z^\top \mathbf J.
\]

\noindent Taking expectation over $\mathbf z$:
\[
\mathbb E_{\mathbf z}\!\left[g(\mathbf z) g(\mathbf z)^\top\right]
= \mathbf J^\top \mathbb E_{\mathbf z}\!\left[\mathbf z \mathbf z^\top\right] \mathbf J.
\]

\noindent Since $\mathbf z \sim \mathcal N(\mathbf 0, \mathbf I)$, we have
\[
\mathbb E_{\mathbf z}[\mathbf z \mathbf z^\top] = \mathbf I,
\]
and therefore
\[
\mathbb E_{\mathbf z}\!\left[g(\mathbf z) g(\mathbf z)^\top\right]
= \mathbf J^\top \mathbf J.
\]

This shows that the random matrix
$(\mathbf J^\top \mathbf z)(\mathbf J^\top \mathbf z)^\top$ is an unbiased estimator of $\mathbf{J}^\top \mathbf{J}$. In practice, averaging over $K$ independent probes $\{\mathbf z_k\}_{k=1}^K$ yields
\[
\widehat{\mathbf G}
= \frac{1}{K} \sum_{k=1}^K
(\mathbf J^\top \mathbf z_k)(\mathbf J^\top \mathbf z_k)^\top,
\]
with $\mathbb E[\widehat{\mathbf G}] = \mathbf J^\top \mathbf J$.

\clearpage
\section{Additional results}
\label{supp:results}

In this section we extend the results from the main paper. Specifically, we provide additional qualitative analysis of task-specificity of SAE latents (\cref{supp:task-specificity}), extend top-1 accuracy evaluations to measure agreement with the original model's predictions (\cref{supp:agreement}), and show how downstream accuracy depends on the number of retained directions $t$ (\cref{supp:find_k}).

\subsection{Additional qualitative analysis}
\label{supp:task-specificity}
Here we extend the random concepts visualized in \cref{fig:casestudy_qualitative}. We visualize random latents of standard SAE on the left column, and random latents of \ours SAE ($\alpha=8$) on the right. We observe that for standard SAE there are many concepts dedicated to irrelevant concepts, whereas for \ours a larger portion are dog-related.

\begin{figure}[t!]
    \centering
    \input{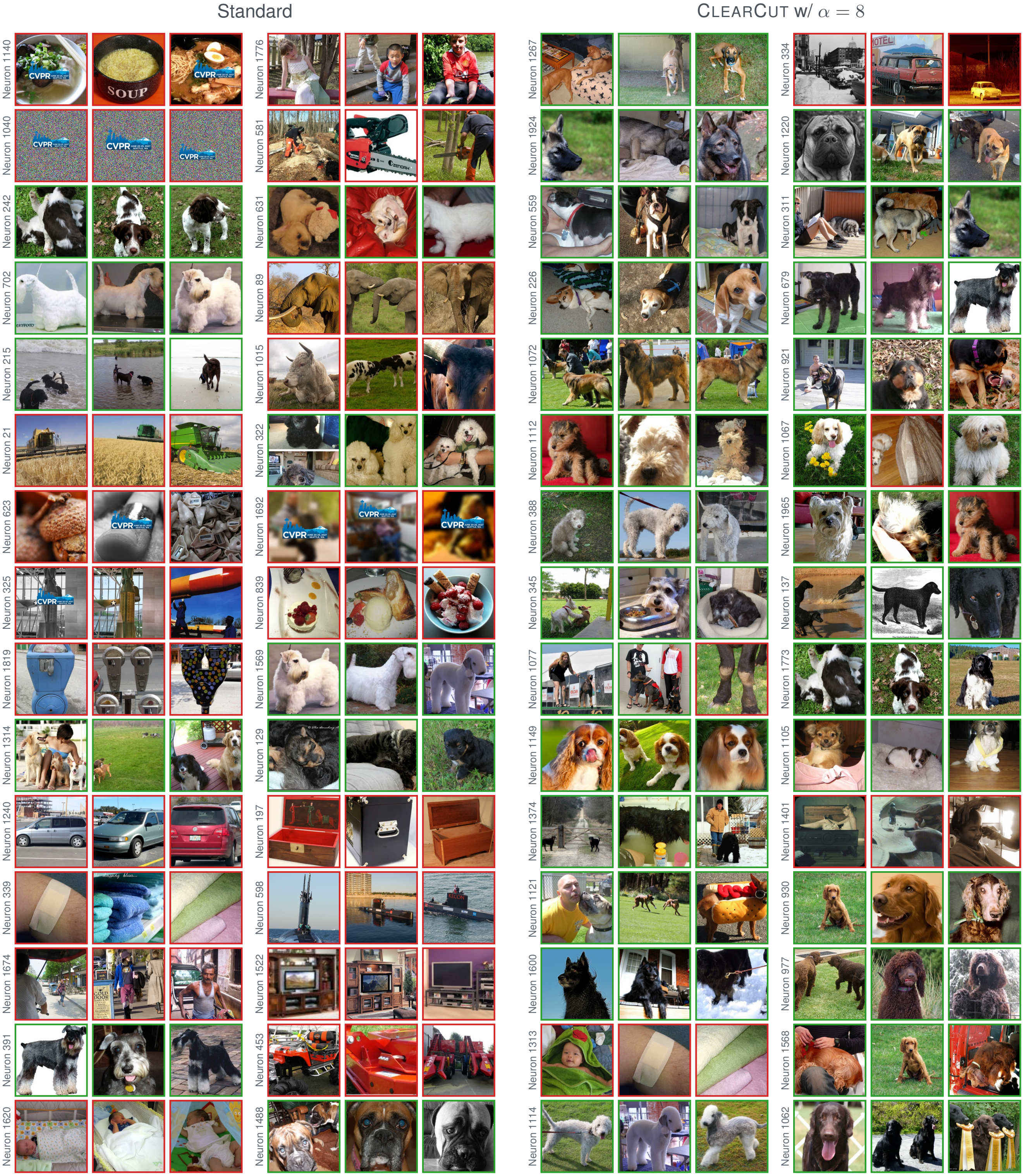}
    \vspace{-0.8em}
    \caption{\textbf{Additional qualitative examples of task-specific features.} We show the three strongest activating validation images for $30$ randomly sampled features from each of the standard and \ours-trained SAEs ($\alpha=8$), using the same checkpoints as the main-paper qualitative comparison. Green borders indicate images from the specialist's dog breeds; red borders indicate unrelated ImageNet classes or logo images. \ours learns more features associated with the relevant dog breeds with very few unrelated concepts.}
    \label{appendix:fig:qualitative}
\end{figure}

\subsection{Agreement with the original model}
\label{supp:agreement}

\begin{figure}[h!]
    \centering
    \def\paretocoldir{figures/pareto_front_single_col_agreement}%
    \def\paretocolwidth{0.5\linewidth}%
    \resizebox{0.8\linewidth}{!}{\input{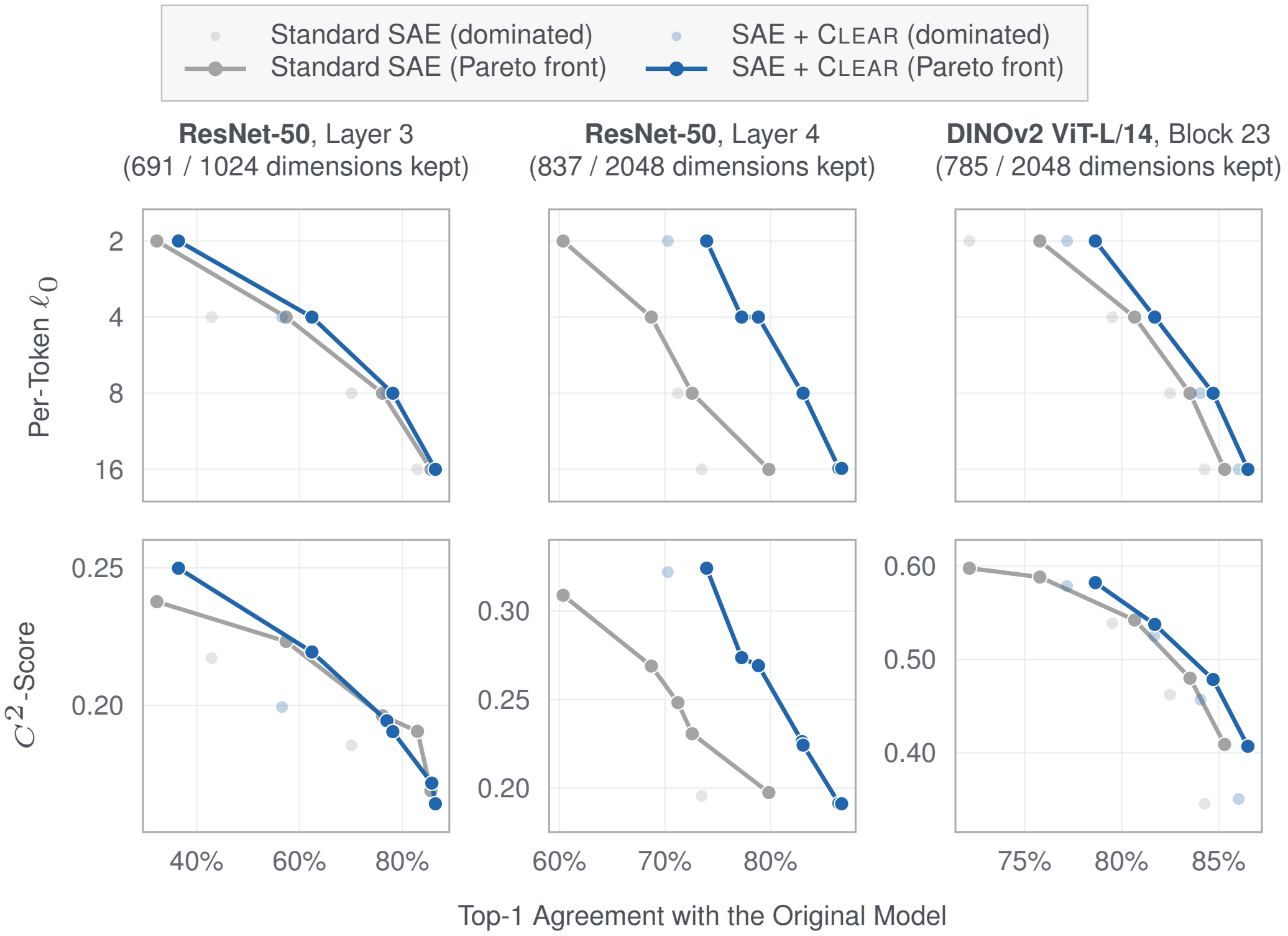}}
    \caption{\textbf{\oursOne across models and layers, measured by agreement with the original model.}
        The same TopK SAE sweep as in \cref{fig:sae_pareto} in the main paper ($1024$ features, $K \in \{2, 4, 8, 16\}$, $LR \in \{1e-3, 1e-4\}$), with ImageNet accuracy replaced by top-1 agreement with the original model, \ie the fraction of validation images for which the model with the SAE reconstruction spliced in predicts the same class as the original model. \textbf{Top:} \oursOne (blue) shifts the sparsity--agreement Pareto front toward higher agreement ($\nearrow$). \textbf{Bottom:} C$^2$-score, as in \cref{fig:sae_pareto}.}
    \label{app:sae_pareto_agreement}
\end{figure}

In \cref{fig:sae_pareto} of the main paper, we measured output fidelity using the downstream model's ImageNet accuracy under SAE reconstruction. In \cref{app:sae_pareto_agreement}, we extend this evaluation and report top-1 agreement with the original model, \ie the fraction of validation images on which the spliced model predicts the same class as the original model, for the same SAEs.
The results are consistent with \cref{fig:sae_pareto}: \oursOne shifts the sparsity--agreement Pareto front toward higher agreement across all three settings, with the largest gains in the sparser regimes.
For instance, at $K=4$, \oursOne increases agreement from $57.4\%$ to $62.4\%$ for ResNet-50 Layer 3, from $68.7\%$ to $78.9\%$ for ResNet-50 Layer 4, and from $80.7\%$ to $81.7\%$ for DINOv2 ViT-L/14 Block 23.

\subsection{Number of retained directions}
\label{supp:find_k}

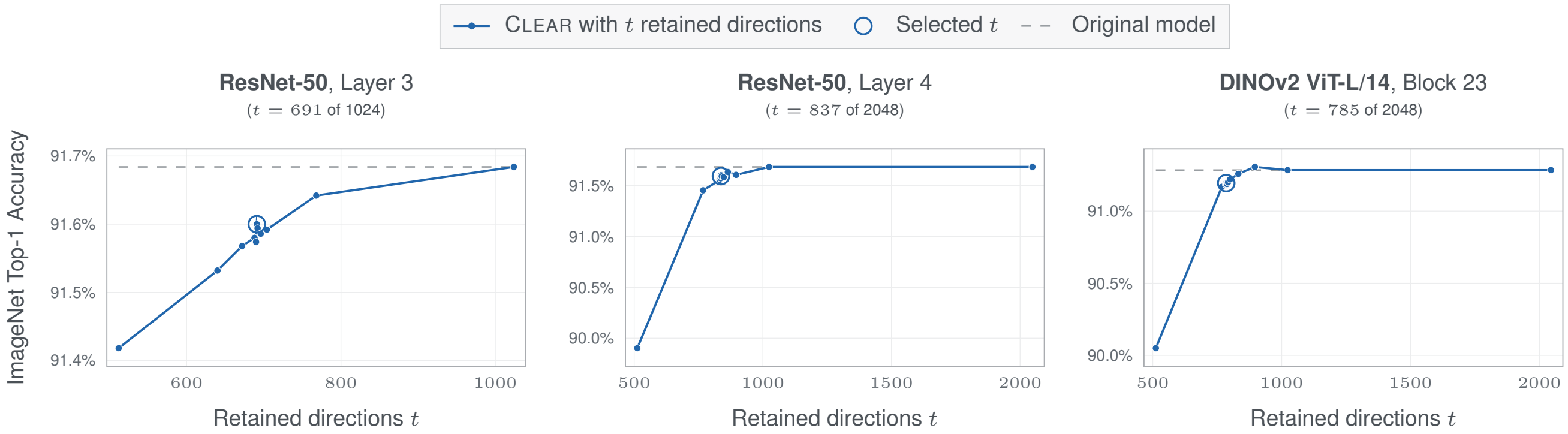
\begin{figure}[h!]
    \centering
    \def\findkdir{figures/find_k}%
    \def\findkwidth{\linewidth}%
    \pgfplotstableread[col sep=tab]{\findkdir/panels.tsv}\fkpanels
\begin{tikzpicture}
\def\FigureFont{\sffamily}
\def\PanelHeight{24mm}
\def\ColumnGap{11mm}
\def\LeftMargin{12mm}
\def\RightMargin{2mm}
\def\LegendOffset{1.5mm}
\definecolor{cleaningBlue}{HTML}{2166AC}
\definecolor{ink}{HTML}{4B5157}
\definecolor{secondary}{HTML}{626970}
\def\CleanedLabel{\oursOne{} with $t$ retained directions}
\def\SelectedLabel{Selected $t$}
\def\BaselineLabel{Original model}
\def\LegendSymbol#1{\tikz[baseline=-0.5ex]{
  \path[use as bounding box] (0,-1mm) rectangle (4mm,1mm);#1}}
\pgfmathsetlengthmacro{\PanelWidth}{(\findkwidth-\LeftMargin-\RightMargin-(3-1)*\ColumnGap)/3}
\pgfplotsset{
  cleaned/.style={mark=*,mark size=1.1pt,color=cleaningBlue,line width=0.7pt,mark options={draw=white,line width=0.2pt}},
  selected/.style={only marks,mark=o,mark size=2.6pt,color=cleaningBlue,line width=0.6pt},
  original model/.style={no markers,dashed,color=secondary!65,line width=0.5pt},
  panel/.style={width=\PanelWidth,height=\PanelHeight,scale only axis,
    axis line style={secondary!55,line width=0.35pt},
    tick style={draw=none},major tick length=0pt,minor tick length=0pt,
    tick label style={font=\FigureFont\tiny,text=secondary},
    label style={font=\FigureFont\scriptsize,text=ink},
    title style={font=\FigureFont\scriptsize,text=ink,align=center},
    grid=major,grid style={secondary!12,line width=0.25pt},
    enlarge x limits=0.03,enlarge y limits=0.1,scaled ticks=false,
    xticklabel style={/pgf/number format/1000 sep={}},
    yticklabel={\pgfmathprintnumber[fixed,fixed zerofill,precision=1,assume math mode]{\tick}\%},
    xlabel={Retained directions $t$}}
}
\tikzset{font=\FigureFont\scriptsize,text=ink}
\pgfplotstableread[col sep=tab]{\findkdir/resnet50_layer4.tsv}\fkdata
\pgfplotstablegetelem{0}{t}\of{\fkpanels}\let\fkt\pgfplotsretval
\pgfplotstablegetelem{0}{top1_t}\of{\fkpanels}\let\fktop\pgfplotsretval
\pgfplotstablegetelem{0}{intact}\of{\fkpanels}\let\fkintact\pgfplotsretval
\pgfplotstablegetelem{0}{dim}\of{\fkpanels}\let\fkdim\pgfplotsretval
\pgfplotstablegetelem{0}{tmin}\of{\fkpanels}\let\fktmin\pgfplotsretval
\pgfplotstablegetelem{0}{tmax}\of{\fkpanels}\let\fktmax\pgfplotsretval
\begin{axis}[panel,name=panel0,ylabel={ImageNet Top-1 Accuracy},title={\textbf{ResNet-50}, Layer 3\\{\tiny ($t = \fkt$ of \fkdim)}}]
\addplot[original model] coordinates {(\fktmin,\fkintact) (\fktmax,\fkintact)};
\addplot[cleaned] table[x=t,y=top1]{\fkdata};
\addplot[selected] coordinates {(\fkt,\fktop)};
\end{axis}
\pgfplotstableread[col sep=tab]{\findkdir/resnet50_layer4_out.tsv}\fkdata
\pgfplotstablegetelem{1}{t}\of{\fkpanels}\let\fkt\pgfplotsretval
\pgfplotstablegetelem{1}{top1_t}\of{\fkpanels}\let\fktop\pgfplotsretval
\pgfplotstablegetelem{1}{intact}\of{\fkpanels}\let\fkintact\pgfplotsretval
\pgfplotstablegetelem{1}{dim}\of{\fkpanels}\let\fkdim\pgfplotsretval
\pgfplotstablegetelem{1}{tmin}\of{\fkpanels}\let\fktmin\pgfplotsretval
\pgfplotstablegetelem{1}{tmax}\of{\fkpanels}\let\fktmax\pgfplotsretval
\begin{axis}[panel,name=panel1,at={(panel0.south east)},anchor=south west,xshift=\ColumnGap,title={\textbf{ResNet-50}, Layer 4\\{\tiny ($t = \fkt$ of \fkdim)}}]
\addplot[original model] coordinates {(\fktmin,\fkintact) (\fktmax,\fkintact)};
\addplot[cleaned] table[x=t,y=top1]{\fkdata};
\addplot[selected] coordinates {(\fkt,\fktop)};
\end{axis}
\pgfplotstableread[col sep=tab]{\findkdir/dinov2_vitl14_fc.tsv}\fkdata
\pgfplotstablegetelem{2}{t}\of{\fkpanels}\let\fkt\pgfplotsretval
\pgfplotstablegetelem{2}{top1_t}\of{\fkpanels}\let\fktop\pgfplotsretval
\pgfplotstablegetelem{2}{intact}\of{\fkpanels}\let\fkintact\pgfplotsretval
\pgfplotstablegetelem{2}{dim}\of{\fkpanels}\let\fkdim\pgfplotsretval
\pgfplotstablegetelem{2}{tmin}\of{\fkpanels}\let\fktmin\pgfplotsretval
\pgfplotstablegetelem{2}{tmax}\of{\fkpanels}\let\fktmax\pgfplotsretval
\begin{axis}[panel,name=panel2,at={(panel1.south east)},anchor=south west,xshift=\ColumnGap,title={\textbf{DINOv2 ViT-L/14}, Block 23\\{\tiny ($t = \fkt$ of \fkdim)}}]
\addplot[original model] coordinates {(\fktmin,\fkintact) (\fktmax,\fkintact)};
\addplot[cleaned] table[x=t,y=top1]{\fkdata};
\addplot[selected] coordinates {(\fkt,\fktop)};
\end{axis}
\path (panel0.west |- current bounding box.north) -- (panel2.east |- current bounding box.north)
  node[midway,above=\LegendOffset,font=\FigureFont\scriptsize,
    draw=secondary!40,fill=secondary!5,line width=0.3pt,inner xsep=1.5mm,inner ysep=1mm] {
    \setlength{\tabcolsep}{0.8mm}%
    \begin{tabular}{@{}ll@{\hspace{2.5mm}}ll@{\hspace{2.5mm}}ll@{}}
    \LegendSymbol{\draw[cleaningBlue,line width=0.7pt] (0,0)--(4mm,0);\fill[cleaningBlue] (2mm,0) circle (1.1pt);}
      & \CleanedLabel
      & \LegendSymbol{\draw[cleaningBlue,line width=0.6pt] (2mm,0) circle (2.6pt);}
      & \SelectedLabel
      & \LegendSymbol{\draw[secondary!65,dashed,line width=0.5pt] (0,0)--(4mm,0);}
      & \BaselineLabel
    \end{tabular}
  };
\end{tikzpicture}%
    \caption{\textbf{Downstream accuracy against the number of retained directions $t$.} Here we report top-1 accuracy of each model on a 50K subset of training samples with its representation cleaned by \oursOne, at every $t$ evaluated by the binary search of \cref{app:sparsity_accuracy}. The dashed line shows the original model's accuracy on these images; the circle marks the selected $t$, the smallest value within $0.1$ percentage points of it, which is used for cleaning experiments in \cref{fig:sae_pareto,app:sae_pareto_agreement}.}
    \label{app:fig:find_k}
\end{figure}

In \cref{app:sparsity_accuracy}, we choose the number of retained directions $t$ for each model by binary search. \Cref{app:fig:find_k} reports the downstream top-1 accuracy on a subset of training samples at every $t$ the search evaluated.
Accuracy saturates well before the full dimensionality: with $t=512$ retained directions, accuracy drops by only $0.3$ percentage points for ResNet-50 Layer 3 (of $1024$ dimensions), and by $1.8$ and $1.2$ points for ResNet-50 Layer 4 and DINOv2 Block 23 (of $2048$). Beyond the selected $t$, accuracy stays within $0.1$ points of the original model, so the remaining $33\%$ (ResNet-50 Layer 3), $59\%$ (ResNet-50 Layer 4) and $62\%$ (DINOv2 Block 23) of the directions can be replaced by their mean at almost no cost in accuracy.

\end{document}